%% file: main.tex
\documentclass[letterpaper,twocolumn,10pt]{article}
\usepackage{usenix2019_v3}
\microtypecontext{spacing=nonfrench}

\usepackage{tikz}
\usepackage{amsmath}

\usepackage{booktabs}
\usepackage{multirow}
\usepackage{graphicx}
\usepackage{array}
\usepackage{tabularx}
\usepackage{subcaption}
\usepackage{enumitem}
\usepackage{algorithm}
\usepackage[noend]{algpseudocode}
\usepackage{xspace}
\usepackage{titlesec}
\titlespacing*{\section}{0pt}{6pt plus 2pt minus 2pt}{3pt plus 1pt minus 1pt}
\titlespacing*{\subsection}{0pt}{5pt plus 1.5pt minus 1pt}{2pt plus 1pt minus 0.5pt}
\titlespacing*{\subsubsection}{0pt}{4pt plus 1pt minus 1pt}{1.5pt plus 0.5pt minus 0.5pt}
\newcommand{\portal}{\textsc{PORTAL}\xspace}
\definecolor{softred}{RGB}{165,80,80}
\definecolor{softgreen}{RGB}{70,120,90}
\newcolumntype{N}{>{\centering\arraybackslash}p{\dimexpr(\textwidth-.25\textwidth-\arrayrulewidth)/10\relax}}

\begin{document}

\date{}

\title{\Large \bf Just Redefine the Portal: \\
Freeing Agent Context Management from Prefix-Cache Awareness}

\author{
{\rm Ruoling Qi}$^{1,2,*,\S}$\quad
{\rm Yirui Liu}$^{2,*,\dagger}$\quad
{\rm Xuaner Wu}$^{2}$\quad
{\rm Zimo Zhang}$^{2}$\quad
{\rm Yuxin Jin}$^{2}$\quad \\[2pt]
{\rm Jiawei Shao}$^{2,\dagger}$\quad
{\rm Yin Chen}$^{2}$ \\[6pt]
$^{1}$Shanghai Jiao Tong University \quad
$^{2}$Institute of Artificial Intelligence (TeleAI), China Telecom \\
} 

\maketitle

\begingroup
\renewcommand\thefootnote{}%
\footnotetext{%
\hspace{-1.8em}
$^{\S}$Work done during an internship at TeleAI.\\ 
$^{*}$Equal contribution.\; \\
$^{\dagger}$Corresponding author.\; \\
\texttt{Ruoling Qi: qiruoling760@sjtu.edu.cn} \\
\texttt{Yirui Liu: yiruiliu926@gmail.com}}%
\addtocounter{footnote}{-1}%
\endgroup

\input{Sections/00_abstract}
\input{Sections/01_introduction_v3}
\input{Sections/02_background_and_motivation_v3}
\input{Sections/03_challenges_v3}

\input{Sections/04_method_v3}
\input{Sections/05_implementation}
\input{Sections/06_evaluation_v3}
\input{Sections/07_related_work}
\input{Sections/08_conclusion}

\bibliographystyle{unsrt}
\bibliography{reference}

\clearpage
\input{Sections/09_appendix}

\end{document}

%% file: Sections/00_abstract.tex
\begin{abstract}
Multi-turn LLM agents rely on context management for concise prompts and prefix caching for KV-cache reuse.
However, editing historical prompts breaks prefix matching and triggers recomputation, forcing prefix-aware heuristics that retain irrelevant context---hurting quality and inflating memory.

We present \portal, a serving protocol and prefix-caching system built around a stateless, token-level \textit{visibility control} primitive: the harness sends the unchanged prompt with a binary visibility sequence, while the engine preserves prefix reuse and attends only over visible tokens.
\portal co-designs this interface with a shared two-color radix tree for compatibility with existing primitives, introduces a pool-scoped \texttt{view\_req\_to\_token} table for FlashAttention-3 and CUDA-Graph execution over paged KV caches, and decouples GPU HBM eviction from radix-tree deletion for visibility-aware cache management. Evaluated in SGLang under existing context policies across four models and real traces, \portal sustains $\sim$98\% cache hit rates with comparable or higher pass rates, cuts uncached prefill by 63.3\%--86.0\%, and speeds up serving by 1.60$\times$--2.45$\times$ over re-prefill (1.62$\times$--18.12$\times$ over AKV) with $<$0.6\% TPOT overhead.
\end{abstract}

%% file: Sections/01_introduction_v3.tex
\section{Introduction}
\label{sec:intro}

LLM applications have entered the agentic era. By interleaving thinking (LLM reasoning) with acting (tool use and environment interaction)~\cite{yao2023reactsynergizingreasoningacting}, LLM-based agents now support much richer, multi-turn tasks such as software development~\cite{jimenez2024swebench,yang2024sweagent,wang2025openhands,zeng2026davincidev}, web research~\cite{zhou2024webarena,he2024webvoyager,wei2025browsecompsimplechallengingbenchmark,du2026deepresearch}, and computer use~\cite{xie2024osworld,rawles2025androidworld,aggarwal2026programming}. To meet the growing demand for serving such agentic workloads effectively and efficiently, researchers and engineers have invested effort across different layers of the system. For example, at the agent-harness layer, context management techniques dynamically construct concise, task-relevant input prompts to support effective LLM reasoning~\cite{anthropic2025context,packer2023memgpt,headroom2026}. At the inference-system layer, prefix caching reuses KV caches to avoid redundant prefill computation, accelerating cross-turn inference~\cite{zheng2024sglang,kwon2023efficient,qin2024mooncake}.

\begin{figure}[t]
    \centering
    \includegraphics[width=\linewidth]{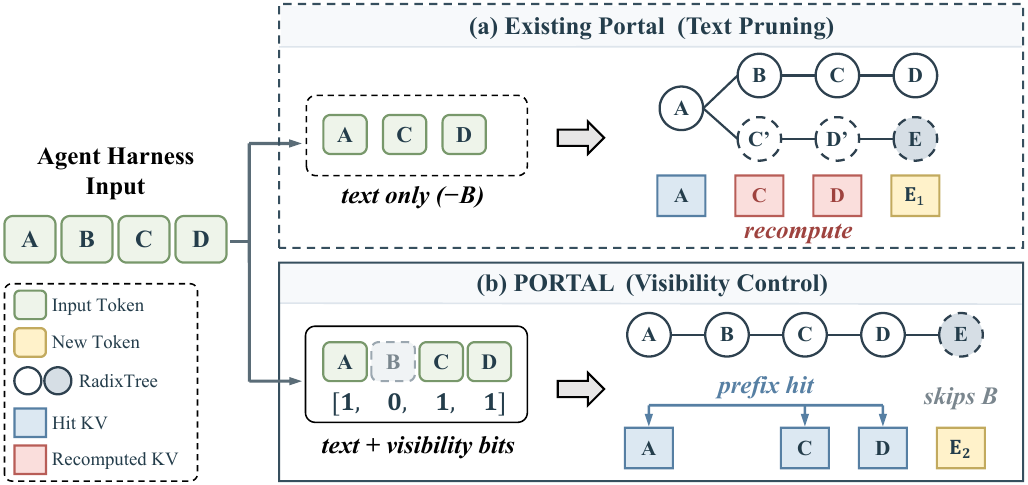}
    \caption{\textbf{Text pruning vs.\ visibility control.} (a)~Pruning \texttt{B} breaks the prefix after \texttt{A}, forcing \texttt{C,D} recomputation. (b)~Sending the unchanged prompt with visibility bits \texttt{[1,0,1,1]} preserves a full prefix hit while masking \texttt{B} from attention.}
    \label{fig:intro_primitive}
\end{figure}

As context management and prefix caching serve distinct responsibilities, a natural design choice is to decouple these two layers: harness designers focus purely on providing a concise, effective prompt to the LLM at each turn, while system designers focus on maximizing serving efficiency via prefix caching. However, naive decoupling breaks down in existing serving stacks: independent context management can undermine prefix caching. Context management routinely modifies historical text that the LLM has already processed---such as pruning outdated tool outputs, restoring previously removed content, or compacting earlier turns into summaries. Since prefix caching relies on an exact prefix match over the previously processed token sequence, such edits inevitably break the prefix, lowering the KV-cache hit rate and triggering redundant prefill computation (Figure~\ref{fig:intro_primitive}(a)).

To mitigate this, modern harness designers explicitly couple the two layers by adopting a prefix-aware design philosophy---instead of focusing purely on providing a concise, effective prompt at each turn, they also try to minimize prefix invalidation. For example, some harnesses delay pruning until the context reaches a length threshold or enough outdated content builds up, pruning it all at once to reduce how often the cached prefix is broken (e.g., Anthropic's \texttt{clear\_at\_least}~\cite{anthropic2025contextediting}, OpenHands~\cite{wang2025openhands}, and Gemini CLI~\cite{google2025geminicli}). Others go further by restricting edits to newly appended outputs so that the historical prefix remains unchanged (e.g., Headroom~\cite{headroom2026realignment}). While these prefix-aware heuristics help preserve cache hit rates, they incur two key costs. First, because the context is no longer pruned purely by semantic relevance, outdated or irrelevant content stays in the prompt, distracting the LLM's attention and degrading reasoning quality~\cite{liu2023lostmiddlelanguagemodels,shao2026contextlanguagemodels}. Second, retaining unpruned history forces the inference engine to store and attend over a longer KV cache, increasing GPU memory pressure and attention overhead and thus degrading overall serving performance. Together, these limitations raise a natural question:

\vspace{4pt}
\noindent\fcolorbox{black!35}{black!3}{%
  \parbox{\dimexpr\columnwidth-2\fboxsep-2\fboxrule\relax}{%
    \textit{Can we free agent context management from prefix-caching constraints, enabling harnesses to construct more concise, task-relevant prompts at each turn while still preserving high KV-cache reuse and low memory overhead?}%
  }%
}
\vspace{4pt}

\textbf{Key Insight.} To answer this question, our key insight---as reflected in the title---is to redefine the portal (i.e., the serving interface) between the agent-harness layer and the inference-system layer. Instead of sending a pure text prompt, we introduce a \textit{visibility control} primitive that allows the agent-harness layer to send an extra binary indicator sequence along with the text prompt. Each bit specifies whether the corresponding token in the prompt is visible or invisible in the current turn. Such a simple interface opens a new way to decouple the harness and inference layers: the context manager can focus on selecting concise, task-relevant prompts simply by toggling visibility bits without modifying the prompt text; meanwhile, the inference engine can bypass prefix-breaking cache misses by matching prefixes against the unchanged prompt to preserve KV-cache reuse and applying visibility-masked sparse attention over the visible tokens specified by the context manager (Figure~\ref{fig:intro_primitive}(b)). Note that because reused suffix KV caches retain their original representations and positions rather than being recomputed after masking, visibility control is a distinct primitive rather than a bit-exact replica of text pruning; empirically, it achieves comparable or higher task quality across multi-turn agent benchmarks (\S\ref{sec:eval-accuracy}), while remaining composable with exact pruning or compaction whenever needed.

\textbf{Design Goal \& Requirements.} To turn our insight into practice, our goal is to design a new serving interface between the harness layer and the inference-system layer, together with a high-performance prefix-caching serving system, empowering harness designers to build more effective context management policies with fewer prefix-caching constraints. Achieving this goal imposes the following key requirements:

\noindent \textbf{R1: Token-Level Visibility Control Primitive.} The portal should provide a token-level visibility control primitive rather than restricting visibility to coarse, fixed granularities (e.g., whole turns or system-defined blocks). Token-level control enables harnesses to precisely select task-relevant content---such as keeping key diagnostics while hiding verbose logs within a single tool output---instead of being forced to retain irrelevant text or discard useful information together.

\noindent \textbf{R2: Compatibility with Existing Context Management Primitives.} The new visibility control primitive should complement, rather than replace, existing prompt-modifying primitives (e.g., pruning, restoring, and compaction). Harness designers should be able to freely combine these primitives to meet their design needs. For example, as the LLM's context window is finite, a harness can use visibility control in the early rounds and prune or compact the historical prompt when it grows too long.

\noindent \textbf{R3: High Serving Efficiency in Latency and Memory.} The underlying serving system must translate visibility control into tangible end-to-end gains over existing context management primitives such as pruning and restoring. Specifically, it should preserve high prefix-cache reuse for low time-to-first-token (TTFT) without hurting decoding speed (time-per-output-token, TPOT), while also freeing GPU HBM occupied by invisible KV caches so that GPU memory usage scales primarily with the visible context rather than the full history. Otherwise, adopting the new primitive brings little end-to-end benefit to agentic serving.

\textbf{Our Approach \& Contributions.} We present \portal---to the best of our knowledge, the first prefix-caching serving system that natively supports a token-level visibility control primitive, freeing agent context management from prefix-caching constraints.
At the protocol level, \portal co-designs a stateless serving interface---carrying the unchanged prompt, a per-turn binary visibility sequence, and a single switch indicator---with a shared \textit{two-color radix tree} in the inference engine, enabling seamless compatibility with existing prompt-modifying primitives (\textbf{R2}) without silent cache pollution (\S\ref{sec:challenges}, Figure~\ref{fig:challenge_pollution}) or costly re-prefill.
At the system level, \portal delivers both true token-level visibility (\textbf{R1}) and high serving efficiency (\textbf{R3}):
(i)~it introduces a pool-scoped \texttt{view\_req\_to\_token} table to enable paged KV-cache storage and token-level visibility-masked attention to remain compatible with FlashAttention-3 (FA3)~\cite{shah2024flashattention3} and CUDA-Graph execution without KV copies, custom kernels, or decode slowdowns (\textbf{R1, R3}); and
(ii)~it decouples GPU HBM KV-cache eviction from radix-tree node deletion to achieve efficient, visibility-aware KV-cache management under the new primitive, paired with sparse-aware scheduling to turn freed HBM into higher concurrency (\textbf{R3}).

We integrate \portal into SGLang~\cite{zheng2024sglang} and evaluate it under existing context management policies using Qwen3-Coder-30B, Qwen3-Coder-Next, Qwen3.8-27B-FP8, Kimi-Linear-48B-A3B-Instruct and Qwen4-35B-A3B-FP8 on SWE-bench Verified~\cite{jimenez2024swebench}, $\tau^2$-bench~\cite{barres2025tau2bench}, AppWorld~\cite{trivedi2024appworld}, and real multi-turn serving traces. Across agent benchmarks, \portal sustains $\sim$98\% cache hit rates with comparable or higher task pass rates, cutting uncached prefill tokens by 63.3\%--86.0\% on SWE-bench Verified and by 1.71$\times$--3.45$\times$ on $\tau^2$-bench and AppWorld. In online serving, \portal delivers 1.60$\times$--2.45$\times$ end-to-end speedups over re-prefill and 1.62$\times$--18.12$\times$ over AKV~\cite{fu2026cacheengineeringagents} (shrinking the radix tree by 98.4\%), with negligible single-request decode TPOT overhead ($<$0.6\%).

%% file: Sections/02_background_and_motivation_v3.tex
\section{Background}

\subsection{Agent Context Management}
\label{sec:context-management}

Modern LLM agents separate an \textit{agent-harness layer} from the inference engine to manage the execution loop, tool integration, guardrails, and context management~\cite{barbaste2026harness,dhage2026harness,hu2026beyond,xu2026harness2,anthropic2025harnesses,langchain2026harness}.
As a core function of the agent harness, \textit{context management} keeps long-running agents effective across dozens to hundreds of turns~\cite{anthropic2025context,jimenez2024swebench,wei2025browsecompsimplechallengingbenchmark}.
Because each tool call can append thousands of tokens of code, logs, or search results, unmanaged history quickly overflows the model's finite context window; even before reaching that limit, verbose or outdated outputs cause \textit{context rot}~\cite{anthropic2025context,shao2026contextlanguagemodels}, distracting attention and degrading reasoning accuracy~\cite{liu2023lostmiddlelanguagemodels}.

\begin{figure}[t]
    \centering
    \includegraphics[width=0.9\linewidth]{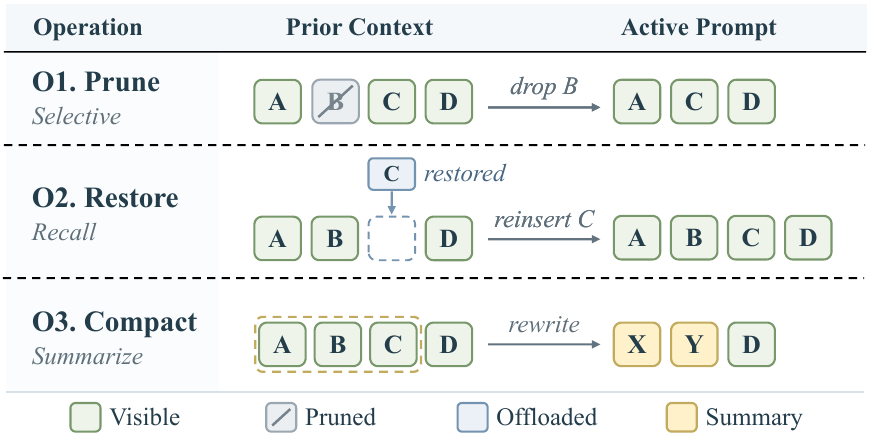}
    \caption{\textbf{Common context management operations in LLM agent frameworks.}}
    \label{fig:context_operations}
\end{figure}

To address this, modern agent frameworks---such as Headroom~\cite{headroom2026}, Letta (formerly MemGPT)~\cite{packer2023memgpt}, and LangChain~\cite{langchain2026middleware}---actively construct a concise, task-relevant prompt from the accumulated interaction history at each turn.
Their policies fall into three common operations (\textbf{O1--O3}), illustrated in Figure~\ref{fig:context_operations}: \textbf{O1} (Selective Pruning) removes irrelevant historical prompts, \textbf{O2} (Restore) reinserts previously removed or offloaded prompts when needed later, and \textbf{O3} (Compact) summarizes or rewrites earlier turns to shrink total length.

\subsection{Prefix Cache Reuse}
\label{sec:prefix-caching}

Modern LLMs predominantly adopt decoder-only causal architectures. During autoregressive generation, the KV cache of each token depends only on its preceding tokens and never changes as new tokens are appended. Consequently, any two requests sharing an identical prompt prefix produce the exact same KV cache for that prefix. Rather than recomputing this prefix from scratch, \textit{prefix caching} stores and reuses the shared KV cache across requests, skipping redundant prefill computation and substantially reducing TTFT. Prefix caching has become a foundational component of both open-source serving engines---such as SGLang's RadixAttention~\cite{zheng2024sglang} and vLLM's automatic prefix caching~\cite{kwon2023efficient}---and large-scale production serving platforms such as Mooncake~\cite{qin2024mooncake} and DeepSeek's persistent KV-cache infrastructure~\cite{deepseek2026v41}.

Prefix caching becomes even more critical in the agentic era. Multi-turn agentic workloads naturally create far more reuse opportunities: as an agent accumulates historical prompts across turns and the harness repeatedly sends this shared history to the inference engine, prefix reuse can save substantial prefill latency and compute. This importance is directly reflected in commercial APIs, where major providers offer steep price discounts for cached input tokens (Appendix~\ref{sec:appendix-pricing}, Table~\ref{tab:cache_pricing})~\cite{openai2026pricing,anthropic2026pricing,deepseek2026pricing,moonshot2026pricing,alibaba2026cache}.

\subsection{Model-Aware Prefix Caching for Evolving Architectures}
\label{sec:model-aware-prefix-caching}

As LLM architectures and attention mechanisms evolve, prefix-caching systems increasingly need to adapt rather than rely on a single uniform design, both to accommodate new model structures and to achieve higher serving performance. Earlier prefix-caching systems rested on a two-part assumption: every preceding token participates in dense attention computation, and every layer in the model follows the same full-attention structure. Classic Transformer variants---including Multi-Head Attention~\cite{vaswani2017attention}, Multi-Query Attention~\cite{shazeer2019fast}, and Grouped-Query Attention~\cite{ainslie2023gqa}---all satisfy this assumption.

Recent long-context models break these two assumptions along both dimensions. First, \textit{sparse attention} mechanisms---such as DeepSeek Sparse Attention~\cite{deepseek2025v32}, which selects only top-$k$ historical tokens---break the dense-token assumption, as not every preceding token participates in attention. Second, \textit{hybrid architectures}---such as Qwen3.8~\cite{qwen2026qwen38} and Kimi-Linear~\cite{kimiteam2025kimi}---break the uniform-layer assumption by interleaving full-attention layers with linear layers like Gated DeltaNet (GDN), Kimi Delta Attention (KDA), and Mamba~\cite{gu2023mamba}. In response, modern serving systems actively adapt prefix caching to these architectures: DeepSeek-V4.1 tailors KV caching and bounded replay for sliding-window and sparse attention~\cite{deepseek2026v41}, SGLang's unified radix cache manages full-attention KV caches alongside recurrent state checkpoints within a single prefix tree~\cite{sglang2026unifiedradix}, and SuffixReplay enables checkpoint-free prefix reuse for hybrid LLMs~\cite{liu2026suffixreplay}. Consequently, a practical prefix-caching system must remain compatible with these evolving architectures rather than assuming uniform dense full attention; we detail how \portal adapts its design to hybrid and sparse-attention models in \S\ref{sec:implementation} and evaluate them in \S\ref{sec:eval} and Appendix~\ref{sec:appendix-qwen4}.

%% file: Sections/03_challenges_v3.tex
\section{Challenges}
\label{sec:motivation}
\label{sec:challenges}

To decouple agent context management from prefix caching through a token-level visibility control primitive while satisfying \textbf{R1--R3}, we must overcome three core challenges spanning the protocol and inference-engine layers.

\begin{figure}
    \centering
    \includegraphics[width=0.85\linewidth]{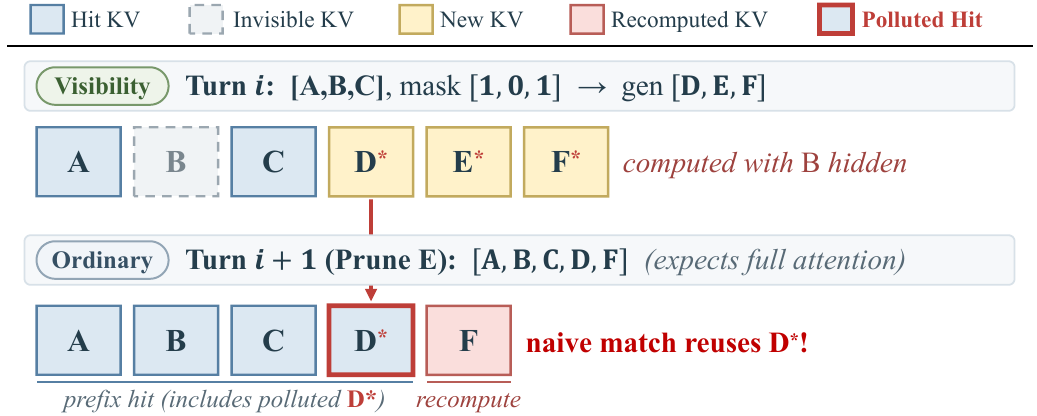}
    \caption{\textbf{Silent cache pollution across primitives.} Under naive prefix matching, Turn~$i{+}1$'s pruning request mistakenly reuses \texttt{D}$^*$ computed with \texttt{B} hidden on Turn~$i$.}
    \label{fig:challenge_pollution}
\end{figure}

\noindent \textbf{C1: A Proper Portal Between the Harness and Inference Layers.}
Designing a clean interface between the harness layer and the inference system is challenging, as a poor design choice can easily violate our design goals and requirements. For example, passing only the unchanged prompt and binary indicator sequence appears sufficient for prefix matching and visibility-masked attention, yet it exposes a subtle compatibility hazard (violating \textbf{R2}). As shown in Figure~\ref{fig:challenge_pollution}, suppose Turn~$i$ applies visibility control to \texttt{[A,B,C]} with mask \texttt{[1,0,1]} (hiding \texttt{B}) to generate \texttt{[D,E,F]}, and Turn~$i{+}1$ switches to traditional pruning---removing \texttt{E} and sending \texttt{[A,B,C,D,F]} under standard full-attention semantics. Under naive token-only matching, the engine reuses the masked KV cache of \texttt{D}, silently forcing traditional pruning to inherit visibility-masked semantics. A straightforward workaround---maintaining a separate radix tree for the visibility control primitive---can incur non-negligible overhead (violating \textbf{R3}): an agent may invoke visibility control at any turn, and once the context grows long, switching to a separate tree triggers costly re-prefill and consumes extra memory. On the other hand, asking the harness to pass richer cache-management information---such as tracking engine cache states or emitting stateful edit histories---would simply reintroduce another form of prefix-awareness, defeating our core design goal.

\noindent \textbf{C2: Granularity Mismatch Between Token-Level Visibility and Paged Execution.}
Supporting token-level visibility conflicts with the fixed-size paged KV-cache management (e.g., $P{=}64$ tokens per page)~\cite{kwon2023efficient} used by modern inference engines. Setting the physical page size to $P{=}1$ naturally accommodates token-level visibility, but restricts the engine's paging configuration and incurs well-known small-page overheads---including finer-grained data movement, memory fragmentation, higher KV-cache management costs, and radix-tree node inflation (violating \textbf{R3}). Conversely, asking the harness to align visibility boundaries to physical pages would reintroduce coupling to engine-internal paging configurations and sacrifice true token-level visibility whenever semantic spans cross page boundaries (violating \textbf{R1}).

\noindent \textbf{C3: KV-Cache Management Under the Visibility Primitive.}
Keeping prompts unchanged preserves prefix hits, but existing prefix caches manage GPU HBM strictly along the full matched prefix---updating LRU timestamps across the entire path and evicting bottom-up only from leaf nodes. Under the visibility primitive, this forces the KV caches of masked-out (invisible) tokens to stay resident in scarce GPU HBM whenever downstream visible suffixes remain active, wasting HBM capacity, crowding out active visible prefixes, and limiting serving concurrency (violating \textbf{R3}). Conversely, managing radix-tree eviction purely by which KV caches actually participate in attention would evict and delete invisible radix tree \textit{interior} nodes ahead of their leaves, severing prefix paths and breaking suffix reuse.
%

%% file: Sections/04_method_v3.tex
\section{Design}
\label{sec:design}

This section presents the design of \portal, organized into two parts that address \textbf{C1--C3}.
First, \S\ref{sec:protocol} introduces \portal's \textit{protocol design}---a stateless serving interface co-designed with a shared two-color radix tree and visibility-masked execution semantics (\textbf{C1}).
Second, \S\ref{sec:system_design} details \portal's \textit{system design}, bridging the granularity mismatch between paged KV-cache storage and token-level visibility-masked attention for efficient FA3 and CUDA-Graph execution (\textbf{C2}), and introducing visibility-aware KV-cache management with sparse-aware scheduling to keep invisible KV caches out of scarce GPU HBM without breaking prefix continuity (\textbf{C3}).

\subsection{Protocol Design}
\label{sec:protocal}
\label{sec:protocol}

To resolve \textbf{C1}, \portal's protocol is a lightweight \textit{interface--backend co-design}: it keeps the serving interface simple so agent harnesses need not become aware of backend caching internals, while still providing the inference engine with just enough information to support all context primitives safely (\textbf{R2}) and efficiently (avoiding the overhead of a separate radix tree, \textbf{R3}). Our key idea rests on a simple observation: although harnesses use diverse context management primitives (\textbf{O1--O3} and visibility control), from the inference engine's perspective they fall into just \textit{two classes}---standard full-attention primitives and visibility control. Accordingly, \portal pairs a minimal stateless interface (\S\ref{sec:stateless_interface}) with a shared \textit{two-color radix tree} (\S\ref{sec:two_color_radix}), and defines dedicated execution semantics for visibility control (\S\ref{sec:visibility_semantics}).

\subsubsection{Stateless Interface}
\label{sec:stateless_interface}
\label{sec:interface_and_radix}
\label{stateless_request_interface}

We design \portal's serving interface as a self-contained 3-tuple. At the $t$-th turn, the harness layer sends $(H_t, V_t, s_t)$ to the inference engine, where $H_t = (x_0, \ldots, x_{L_t-1})$ is the prompt token sequence of length $L_t$, and $V_t$ and $s_t$ are dedicated to the visibility primitive: $V_t = (v_0, \ldots, v_{L_t-1}) \in \{0, 1\}^{L_t}$ is a binary visibility sequence ($v_j = 1$ means token $x_j$ is visible and $v_j = 0$ otherwise), and $s_t \in \{0, \ldots, L_t-1\}$ is a \textit{switch indicator} marking the last token index (0-indexed, inclusive) before the session switched from an ordinary primitive to visibility control. For ordinary requests and traditional prompt-modifying primitives (\textbf{O1--O3}), the harness simply passes the prompt in $H_t$ and omits $V_t$ and $s_t$, behaving identically to existing serving APIs. 

\begin{figure}
    \centering
    \includegraphics[width=\linewidth]{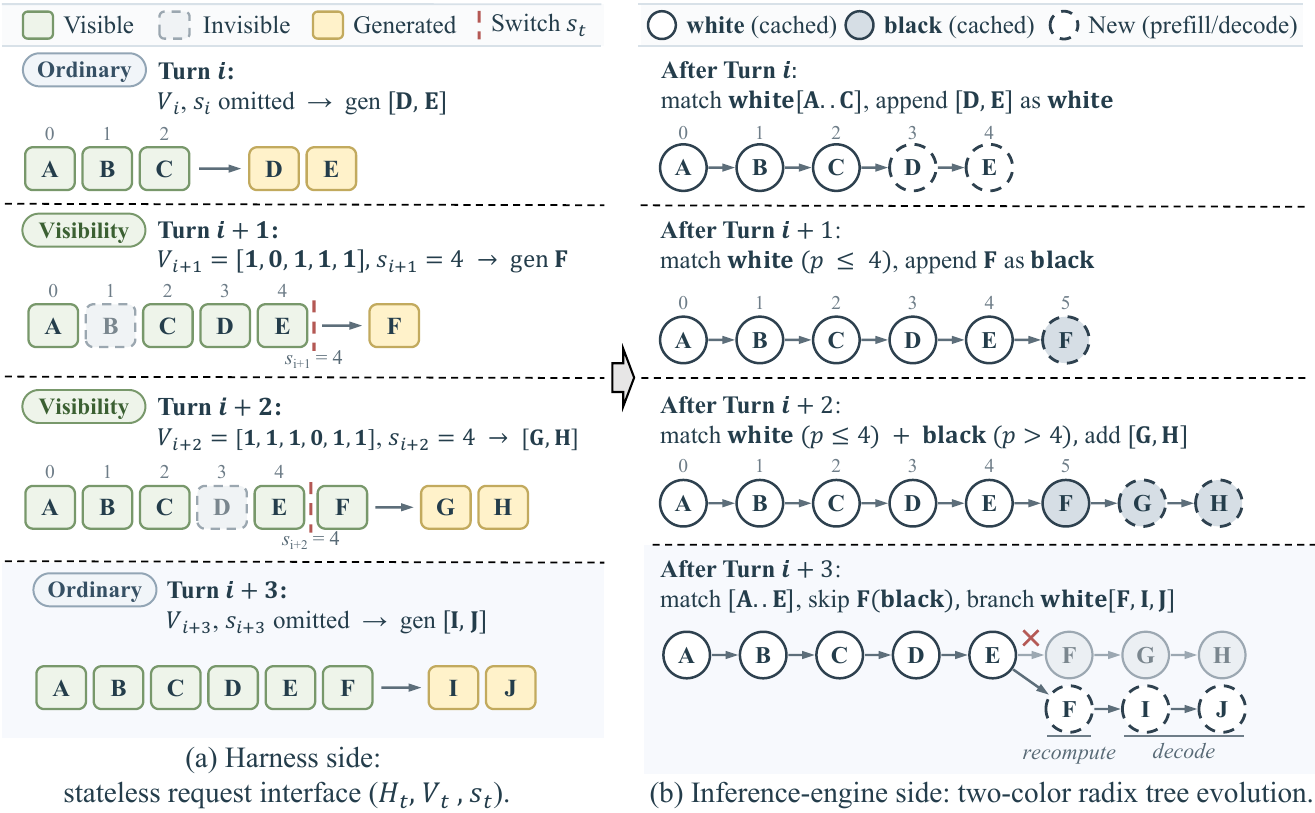}
    \caption{\textbf{Stateless interface and two-color radix tree across four turns.} (a)~Harness requests $(H_t, V_t, s_t)$ switching between ordinary and visibility modes. (b)~Shared two-color radix tree isolating \texttt{white} (unshaded) and \texttt{black} (shaded) nodes.}
    \label{fig:interface_example}
\end{figure}

Figure~\ref{fig:interface_example}(a) illustrates a four-turn example. On Turn~$i$, the harness uses an ordinary primitive with $H_i = \texttt{[A,B,C]}$ (omitting $V_i, s_i$) and receives output \texttt{[D,E]}. On Turn~$i{+}1$, it switches to visibility control, sending $H_{i+1} = \texttt{[A,B,C,D,E]}$, $V_{i+1} = \texttt{[1,0,1,1,1]}$ (hiding \texttt{B}), and $s_{i+1} = 4$ (the last 0-based index of the ordinary prefix \texttt{[A..E]}), generating \texttt{F}. On Turn~$i{+}2$, it remains in visibility control with $H_{i+2} = \texttt{[A,B,C,D,E,F]}$, updates the mask to $V_{i+2} = \texttt{[1,1,1,0,1,1]}$ (restoring \texttt{B} and hiding \texttt{D}), and keeps $s_{i+2} = 4$ unchanged since no primitive switch occurred, generating \texttt{[G,H]}. Finally, on Turn~$i{+}3$, the harness switches back to an ordinary primitive with $H_{i+3} = \texttt{[A,B,C,D,E,F]}$ and omits $V_{i+3}, s_{i+3}$, generating \texttt{[I,J]}.

\subsubsection{Two-Color Radix Tree Data Structure}
\label{sec:two_color_radix}

To manage prefix caches across all context primitives inside a single shared structure, \portal introduces a \textit{two-color radix tree}. Keeping all primitives in one tree avoids the system overhead of building a separate radix tree for visibility control, while strict color isolation eliminates cross-primitive cache pollution. Crucially, the tree operates solely on the $(H_t, V_t, s_t)$ 3-tuple and requires no extra information from the harness.

\textbf{Coloring and Indexing Rules.}
Unlike standard radix trees, the two-color radix tree incorporates an extra 1-bit color into the match key of each node. This color distinguishes tree nodes computed under ordinary primitives (\texttt{white}) from those computed under the visibility primitive (\texttt{black}). Specifically, ordinary requests ($V_t, s_t$ omitted) color all prompt and generated tokens \texttt{white}, whereas visibility-controlled requests color tokens at indices $p \le s_t$ \texttt{white} and all subsequent tokens at $p > s_t$ (both prompt and generated) \texttt{black}. Figure~\ref{fig:interface_example}(b) illustrates this evolution: tokens produced in ordinary Turn~$i$ (\texttt{[D,E]}) are inserted as \texttt{white}, whereas tokens produced after switching to visibility control in Turns~$i{+}1$ and $i{+}2$ (\texttt{F}, \texttt{[G,H]}) are inserted as \texttt{black}; when Turn~$i{+}3$ switches back to an ordinary primitive, it skips \texttt{F}(\texttt{black}) and branches a separate \texttt{white} path for \texttt{[F,I,J]}.

\textbf{Lookup, Re-Prefill, and Insertion.}
Given $(H_t, V_t, s_t)$, prefix lookup traverses a single deterministic path with zero multi-branch ambiguity: an ordinary request matches \texttt{white} nodes throughout, whereas a visibility-controlled request matches \texttt{white} nodes for $p \le s_t$ and switches to \texttt{black} nodes for $p > s_t$. When the longest prefix match ends at index $n < L_t - 1$, the uncached suffix $(n, L_t - 1]$ is re-prefilled before decoding. For an ordinary request, $(n, L_t - 1]$ is re-prefilled unmasked and inserted as \texttt{white}. For a visibility-controlled request, in the common case ($n \ge s_t$), the \texttt{white} prefix $[0, s_t]$ is already cached, so the engine re-prefills $(n, L_t - 1]$ and decodes new outputs under the visibility mask $V_t$ (\S\ref{sec:visibility_semantics})---establishing a new \texttt{black} state if earlier \texttt{black} entries were fully evicted---and inserts them as \texttt{black}; in the cold or evicted-\texttt{white} case ($n < s_t$), the engine first re-prefills the missed \texttt{white} span $(n, s_t]$ unmasked and inserts it as \texttt{white}, then re-prefills $(s_t, L_t - 1]$ and decodes new outputs under $V_t$ as \texttt{black}. Because ordinary requests traverse only \texttt{white} nodes and every \texttt{white} node has only unmasked \texttt{white} ancestors, ordinary primitives remain numerically identical to exact full-attention execution, completely eliminating the silent cache pollution in Figure~\ref{fig:challenge_pollution}.

\subsubsection{Execution Semantics under Visibility Control}
\label{sec:visibility_semantics}
\label{execution_and_reuse_semantics}

\begin{figure}[t]
    \centering
    \includegraphics[width=0.9\linewidth]{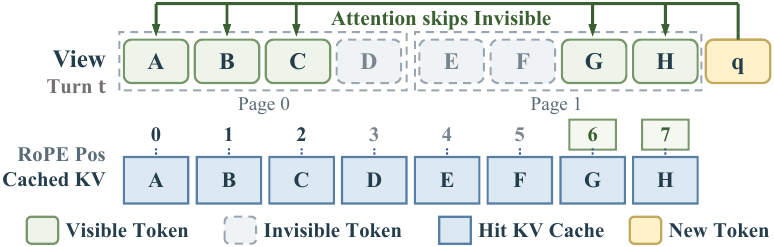}
    \caption{\textbf{\portal's visibility execution.} Query $q$ skips invisible tokens $\{D,E,F\}$, while subsequent visible tokens keep their original RoPE positions (6, 7) and reuse KV caches without recomputation.}
    \label{fig:visibility_protocol}
\end{figure}

When $V_t$ and $s_t$ are omitted, the inference engine executes standard causal full attention and exact prefix caching with zero changes. When visibility control is active ($V_t, s_t$ are provided), \portal applies \textit{visibility-masked attention} (Figure~\ref{fig:visibility_protocol}) while preserving original token positions so KV caches remain directly reusable across turns.

Because existing KV caches of subsequent visible tokens are reused as originally computed rather than recomputed under the updated mask, outputs generated under visibility control differ numerically from physical text pruning---which is precisely why \portal isolates them as \texttt{black} nodes in the two-color radix tree (\S\ref{sec:two_color_radix}). Empirically, this reuse preserves end-to-end agent task quality (\S\ref{sec:eval-accuracy}) while avoiding redundant prefill.

\begin{figure*}[t]
    \centering
    \includegraphics[width=\linewidth]{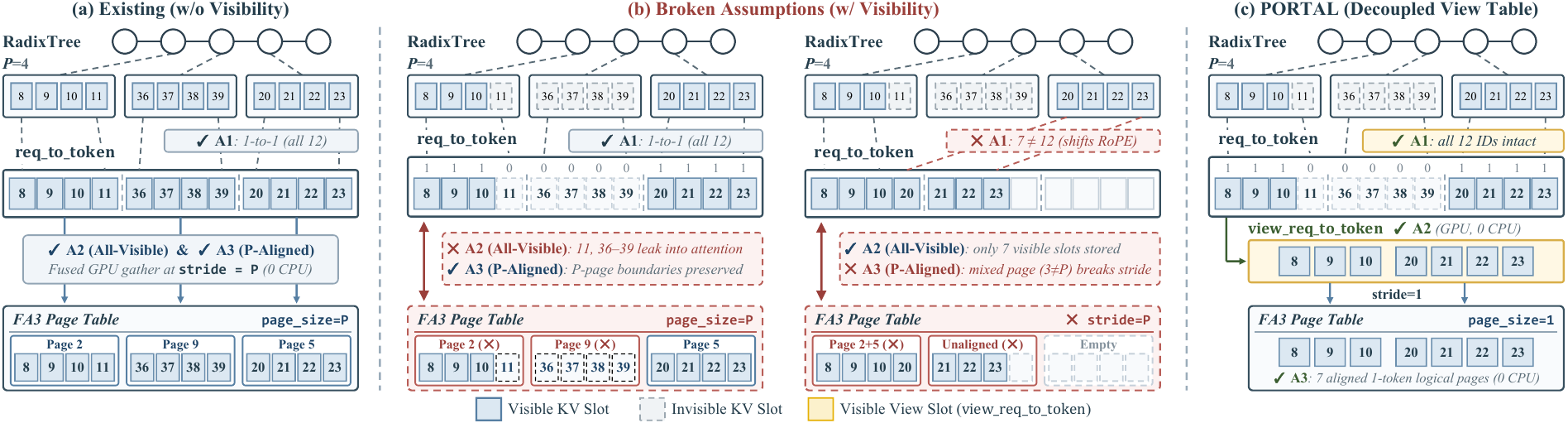}
    \caption{\textbf{Decoupling engine assumptions for token-level visibility.} (a)~Without visibility, \texttt{req\_to\_token} satisfies \textbf{A1--A3}. (b)~With visibility, a single table violates either \textbf{A2} (left) or \textbf{A1} and \textbf{A3} (right). (c)~\portal preserves \textbf{A1} in \texttt{req\_to\_token} while satisfying \textbf{A2--A3} via \texttt{view\_req\_to\_token} and logical \texttt{page\_size}$=1$.}
    \label{fig:tokenlevel_attention}
\end{figure*}

\subsection{System Design}
\label{sec:system_design}

We build \portal on top of SGLang~\cite{zheng2024sglang} to realize the protocol and two-color radix tree in \S\ref{sec:protocol} while overcoming \textbf{C2--C3}: token-level attention and incremental decoding over paged KV caches (\S\ref{tokenlevel_attention_and_incremental_decoding}) and visibility-aware KV-cache management and scheduling (\S\ref{visibility_aware_KVCache_management}), before putting the end-to-end serving pipeline together (\S\ref{sec:putting_together}).

\subsubsection{Token-Level Attention and Incremental Decoding}
\label{tokenlevel_attention_and_incremental_decoding}

To resolve \textbf{C2}, our design choice is to keep both: \portal keeps KV caches managed in standard large physical pages, while allowing the harness to send $V_t$ at token granularity. To maintain high serving efficiency (\textbf{R3}), \portal must preserve core inference-engine optimizations such as FA3 and CUDA Graph decoding rather than bypassing them. However, token-level visibility breaks three implicit assumptions underlying how engines such as SGLang implement FA3 and CUDA Graphs, so a straightforward implementation either incurs non-negligible overhead or breaks core engine semantics (RoPE and radix-tree updates).

\noindent \textbf{Root Cause: Broken Engine Assumptions under Visibility Control.}
As shown in Figure~\ref{fig:tokenlevel_attention}(a), SGLang maintains a persistent GPU \texttt{req\_to\_token} table that stores each active request's physical KV slots under three implicit assumptions:
\begin{itemize}[leftmargin=*, itemsep=0pt, topsep=2pt, parsep=0pt]
    \item \textbf{A1 (Canonical One-to-One Correspondence):} the KV slots correspond one-to-one with the request's prompt tokens, ensuring that each row's length equals the full prompt length.
    \item \textbf{A2 (All-Visible Participation):} every stored KV slot in the \texttt{req\_to\_token} table participates in attention computation.
    \item \textbf{A3 (Clean Page Alignment):} the stored KV slots are neatly aligned to $P$-token physical page boundaries.
\end{itemize}
\textbf{A1} guarantees correct RoPE positions for newly generated tokens and exact alignment when updating the radix tree upon request completion, while \textbf{A2} and \textbf{A3} let a fused GPU kernel build the stateless \textit{FA3 page table} (used inside the CUDA Graph) by directly reading the \texttt{req\_to\_token} table at fixed $P$-token intervals before each decode step, with zero CPU involvement.

Token-level visibility breaks these assumptions. As shown in Figure~\ref{fig:tokenlevel_attention}(b)-left, keeping all matched KV slots in the \texttt{req\_to\_token} table preserves \textbf{A1}---retaining RoPE and radix-tree correctness---but inevitably includes invisible KV slots in the table; the CPU must therefore step in on each decode step to ensure only visible KV slots enter the \textit{FA3 page table}, which disrupts CPU--GPU overlap and degrades TPOT. Conversely, as shown in Figure~\ref{fig:tokenlevel_attention}(b)-right, writing only visible KV slots into the \texttt{req\_to\_token} table restores \textbf{A2} without per-step CPU filtering, but violates both \textbf{A1} and \textbf{A3}: it shifts RoPE positions of newly generated tokens and breaks radix-tree updates upon request completion, and because visibility is specified at token rather than page granularity, the \textit{FA3 page table} still cannot be loaded directly at $P$-token page boundaries.

\noindent \textbf{Key idea: Decoupling Assumptions via a Pool-Scoped \texttt{view\_req\_to\_token} Table.}
Instead of heavy modifications such as rewriting attention kernels, \portal takes a lightweight path to stay compatible with existing FA3 and CUDA Graph implementations. The key idea is that while RoPE, radix-tree updates, FA3, and CUDA Graphs rely on \textbf{A1--A3}, all three need not hold on the \textit{same} \texttt{req\_to\_token} table. In fact, RoPE positions and radix-tree updates depend only on \textbf{A1}, whereas FA3 and CUDA Graph execution require only \textbf{A2} and \textbf{A3}. \portal therefore decouples them by introducing an extra GPU \texttt{view\_req\_to\_token} table with the same pool-scoped structure as the \texttt{req\_to\_token} table. Under the visibility primitive, we ensure that the \texttt{req\_to\_token} table satisfies \textbf{A1} to guarantee RoPE and radix-tree correctness, while the \texttt{view\_req\_to\_token} table satisfies \textbf{A2} and \textbf{A3} to interface with FA3 and CUDA Graphs.

\noindent \textbf{Maintaining \texttt{view\_req\_to\_token} and \texttt{req\_to\_token}.} Specifically, as shown in Figure~\ref{fig:tokenlevel_attention}(c) for a request using the visibility primitive, after prefix lookup in the two-color radix tree, \portal writes all matched KV slot indices into the \texttt{req\_to\_token} table and only the visible KV slot indices into the \texttt{view\_req\_to\_token} table. As new KV caches are computed, every KV slot index is written to the \texttt{req\_to\_token} table by default, whereas only visible KV slot indices are appended to the \texttt{view\_req\_to\_token} table (since newly decoded tokens are visible by default, decoding requires no visibility check and simply appends each new KV slot index to both tables). Throughout the request's entire lifecycle, the \texttt{req\_to\_token} table therefore maintains \textbf{A1}, and the \texttt{view\_req\_to\_token} table maintains \textbf{A2}. However, this alone is not yet sufficient for \textbf{A3}: because our design pairs page-level KV storage ($P > 1$) with token-level visibility masks, \textit{mixed pages} break $P$-token page alignment. To restore \textbf{A3}, \portal exploits the fact that FA3 and CUDA Graphs can execute at a logical page size (\texttt{FA3\_page\_size}) independent of the KV cache's physical page size $P$: whenever a batch contains mixed pages, \portal sets \texttt{FA3\_page\_size}$=1$, turning every KV slot in the \texttt{view\_req\_to\_token} table into a cleanly aligned 1-token logical page.


\noindent \textbf{Dual-Granularity CUDA Graph Decoding.} Because FA3 requires \texttt{FA3\_page\_size}$=1$ only when a batch contains mixed pages, whereas batches without mixed pages (ordinary requests or page-aligned visibility masks) can execute at \texttt{FA3\_page\_size}$=P$, \portal pre-captures batch-size-bucketed decoding CUDA Graphs for both \texttt{FA3\_page\_size}$=P$ and \texttt{FA3\_page\_size}$=1$. Whenever a batch has no mixed pages, \portal stays on the \texttt{FA3\_page\_size}$=P$ CUDA Graph path, with zero overhead for ordinary requests. For visibility requests, a fused GPU kernel reads active rows directly from \texttt{view\_req\_to\_token}---at stride~$1$ when mixed pages exist or stride~$P$ when page-aligned, falling back to \texttt{req\_to\_token} for ordinary requests in the same batch---into the stateless \textit{FA3 page table} before graph replay, with zero CPU involvement.

\noindent \textbf{Overhead Analysis.} The additional overhead of this design is negligible across all dimensions: (i)~the \texttt{view\_req\_to\_token} table has the same compact size as the existing \texttt{req\_to\_token} table (storing only 4-byte KV slot indices shared across all layers, occupying $<0.2\%$ of GPU HBM); (ii)~the \texttt{view\_req\_to\_token} table is materialized once on the GPU at the prefill-to-decode boundary and updated in place on the GPU on each decode step, avoiding per-step CPU filtering and remaining immune to continuous-batching shifts; and (iii)~because physical KV caches remain laid out contiguously inside $P$-token pages, executing FA3 under \texttt{FA3\_page\_size}$=1$ incurs negligible kernel regression (\S\ref{sec:eval-micro}), keeping single-request decode TPOT overhead below 0.6\% of native execution.

\subsubsection{Visibility-Aware KV Cache Management}
\label{visibility_aware_KVCache_management}

\begin{figure}
    \centering
    \includegraphics[width=\linewidth]{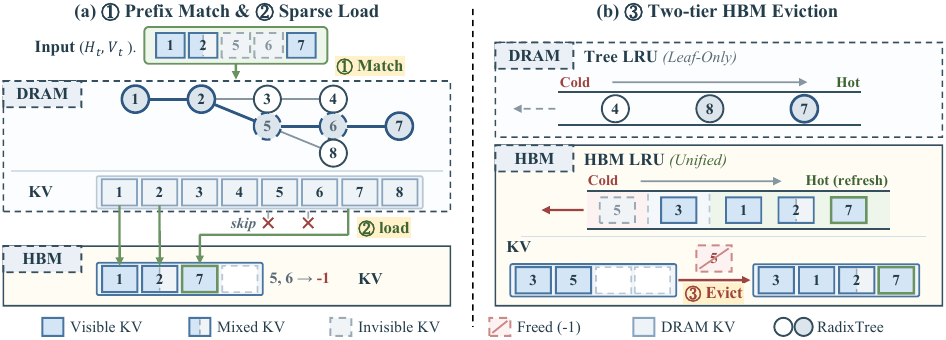}
    \caption{\textbf{Visibility-aware KV-cache management.} \textcircled{\scriptsize 1}~Canonical lookup on $H_t$; \textcircled{\scriptsize 2}~sparse loading skips invisible pages (\texttt{6,7}) as $-1$ placeholders; \textcircled{\scriptsize 3}~HBM eviction frees invisible interior pages while retaining tree nodes and DRAM backups.}
    \label{fig:visibility-aware_cache_management}
\end{figure}

\textbf{Key idea:} To resolve \textbf{C3}, \portal decouples \textit{GPU HBM KV-cache eviction} from \textit{radix-tree node deletion}, while retaining LRU as the underlying policy for both. Specifically, GPU HBM KV-cache pages update their LRU timestamps based on whether their KV caches participate in attention, whereas radix-tree nodes retain the existing prefix-match, leaf-only LRU policy. This allows \portal to evict invisible interior KV-cache pages from scarce GPU HBM while ensuring that the radix tree never contains empty interior nodes---preserving prefix continuity and avoiding recomputation on restore. Based on this idea, \portal coordinates prefix matching (\textcircled{\scriptsize 1}), sparse loading (\textcircled{\scriptsize 2}), and two-tier HBM eviction (\textcircled{\scriptsize 3}) (Figure~\ref{fig:visibility-aware_cache_management}), paired with a lightweight sparse-aware scheduling adaptation.

\textbf{Canonical Prefix Matching and Visibility-Aware Sparse Loading (\textcircled{\scriptsize 1}--\textcircled{\scriptsize 2}).}
During prefix lookup (\textcircled{\scriptsize 1}), \portal matches the input prompt $H_t$ with the radix tree.
For matched prefix pages residing only in DRAM (\textcircled{\scriptsize 2}), \portal inspects each physical page against the visibility sequence $V_t$: \textit{visible} and \textit{mixed} pages (containing at least one visible token) are loaded into GPU HBM via HiCache's layer-pipelined asynchronous transfer, whereas \textit{fully invisible} pages are skipped without allocating GPU HBM KV slots.
When populating the request's \texttt{req\_to\_token} table, \portal writes the allocated GPU HBM KV slot IDs for visible and mixed pages, and fills a sentinel value $-1$ for skipped DRAM-only invisible pages.
Thanks to the decoupled table design in \S\ref{tokenlevel_attention_and_incremental_decoding}, this $-1$ placeholder preserves canonical one-to-one token indexing without holding any GPU HBM KV slots, while remaining safe because \texttt{view\_req\_to\_token} collects only visible KV slots and attention kernels never dereference $-1$.

\textbf{Visibility-Aware Cooling and Two-Tier Interior HBM Eviction (\textcircled{\scriptsize 3}).}
To keep invisible KV caches colder than active visible ones in GPU HBM, \portal updates HBM LRU timestamps only for visible and mixed pages---rather than refreshing the entire matched prefix path on lookup---so invisible pages naturally cool down faster than active visible pages within the same session. Under GPU HBM pressure, \portal frees the GPU HBM KV slots of fully invisible interior pages (whose backups reside in DRAM) in two tiers, without deleting their radix-tree nodes:
\begin{itemize}[leftmargin=*, itemsep=0pt, topsep=2pt, parsep=0pt]
    \item \textbf{Tier-1 (Unlocked Eviction).} Unlocked fully invisible interior pages (\texttt{lock\_ref}$=0$) share the same LRU priority order as unlocked leaf pages. Across sessions, older cold trajectories are evicted before hot ones; within a session, older invisible interior pages are evicted before hotter visible leaves by freeing only their GPU HBM KV slots while preserving their radix-tree nodes and DRAM backups.
    \item \textbf{Tier-2 (Eviction under Active Requests).} Active requests lock their entire canonical prefix path (\texttt{lock\_ref}$+1$) to keep the tree path stable, while incrementing a per-node \texttt{hidden\_lock\_ref} counter for pages they completely hide. When Tier-1 cannot satisfy HBM demand, \portal selects pages hidden by every active request sharing them ($0 < \texttt{hidden\_lock\_ref} == \texttt{lock\_ref}$) that have DRAM backups and no in-flight GPU access, frees their GPU HBM KV slots, and overwrites the corresponding entries in those active requests' \texttt{req\_to\_token} tables with $-1$. Because live decoding reads from the \texttt{view\_req\_to\_token} table (\S\ref{tokenlevel_attention_and_incremental_decoding}), overwriting hidden canonical entries with $-1$ never disrupts active execution.
\end{itemize}
Whenever previously hidden tokens become visible again, their KV caches are reloaded directly from their intact DRAM backups without recomputation.

\textbf{Coordinating Scheduling with Sparse HBM Residency.}
Because skipping or evicting invisible interior pages leaves non-contiguous GPU HBM residency along a radix-tree path, SGLang's native longest-prefix scheduler stops counting HBM hits at the first missing interior page, and strict head-of-line admission can leave freed HBM idle behind a large queued request.
To turn freed HBM into higher concurrency, \portal adapts scheduling with three lightweight rules:
(i)~it groups waiting requests by shared prefix and counts cached tokens \textit{across} missing interior pages, prioritizing groups sharing prefixes with the running batch or retaining more HBM cache;
(ii)~within a DRAM-resident group, it schedules requests with more visible pages first so later requests reuse the loaded HBM pages; and
(iii)~when the head request exceeds remaining HBM, it backfills smaller fitting requests (allowing each blocked request to be bypassed at most once to avoid starvation).

\subsubsection{Putting It All Together}
\label{sec:putting_together}

\begin{figure}[t]
  \centering
  \includegraphics[width=\columnwidth]{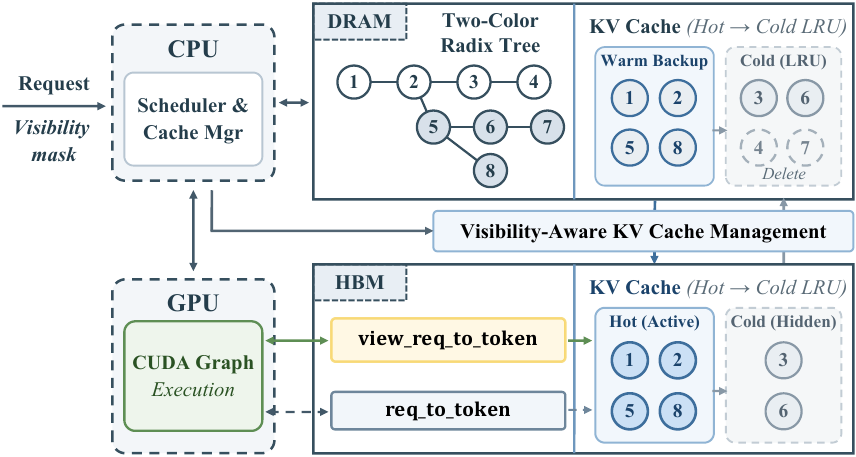}
  \caption{\textbf{End-to-end architecture of \portal.}}
  \label{fig:system_overview}
\end{figure}

Figure~\ref{fig:system_overview} summarizes the end-to-end architecture of \portal.
At each turn, the agent harness sends the stateless 3-tuple $(H_t, V_t, s_t)$ across the \portal interface (\S\ref{sec:stateless_interface}); ordinary requests omit $V_t$ and $s_t$ and follow SGLang's native path with zero overhead.
For visibility-controlled requests, the inference engine performs deterministic prefix lookup in the shared two-color radix tree (\S\ref{sec:two_color_radix}), isolating \texttt{black} visibility-controlled KV caches from \texttt{white} ordinary prefixes while preserving canonical prefix hits.
During cache loading and scheduling, \portal's visibility-aware KV-cache manager loads only visible and mixed pages from DRAM, skips or evicts fully invisible interior pages from GPU HBM without deleting their radix-tree nodes or DRAM backups, and uses sparse-aware scheduling to batch requests into the freed HBM (\S\ref{visibility_aware_KVCache_management}).
Finally, the GPU worker populates the canonical \texttt{req\_to\_token} table (preserving RoPE and radix-tree alignment) alongside the pool-scoped \texttt{view\_req\_to\_token} table, and executes visibility-masked attention (\S\ref{sec:visibility_semantics}) via dual-granularity FA3 CUDA Graphs (\S\ref{tokenlevel_attention_and_incremental_decoding}).

%% file: Sections/05_implementation.tex
\section{Implementation}
\label{sec:implementation}

\textbf{SGLang Integration.}
We implement \portal on top of SGLang~\cite{zheng2024sglang}, building directly on its hierarchical radix cache (\textit{UnifiedRadixCache} and \textit{HiCache}), scheduler, and FA3 backend.
\portal requires no modifications to FA3 CUDA kernels: it switches between logical \texttt{FA3\_page\_size}$=P$ and \texttt{FA3\_page\_size}$=1$ via zero-copy tensor views over the same physical $P$-token KV-cache pool, and captures both execution paths in batch-size-bucketed decoding CUDA Graphs.
On the serving frontend, \portal exposes the stateless $(H_t, V_t, s_t)$ interface through SGLang's OpenAI-compatible HTTP API (compactly encoding $V_t$ as visible token intervals on the wire); requests that omit $V_t$ and $s_t$ bypass all visibility logic and execute on SGLang's native path with zero overhead.

\textbf{Supporting Hybrid Architectures.}
Modern hybrid models (e.g., Qwen3.8~\cite{qwen2026qwen38}) interleave full-attention layers with linear or recurrent layers such as GDN and Mamba.
In SGLang's \textit{UnifiedRadixCache}, each tree node maintains two state components: a memory-intensive full-attention component (\textit{FullComponent}) storing token-level KV caches, and a compact recurrent component (\textit{MambaComponent}) storing state checkpoints that summarize the contiguous prefix.
Unlike token-addressable KV caches, recurrent checkpoints cannot be selectively masked or evicted at arbitrary interior tokens without invalidating their values.
\portal therefore applies visibility-aware sparse loading and two-tier HBM eviction (\S\ref{visibility_aware_KVCache_management}) exclusively to \textit{FullComponent}, while keeping \textit{MambaComponent} checkpoints intact along their canonical prefixes.
During decoding, both layer types are captured inside a single unified CUDA Graph: full-attention layers read from the pool-scoped \texttt{view\_req\_to\_token} table (\S\ref{tokenlevel_attention_and_incremental_decoding}), while recurrent layers continue reading SGLang's native canonical state buffers.

\textbf{Supporting Sparse-Attention Architectures.}
\portal also extends naturally to native sparse-attention models (e.g., Qwen4, evaluated in Appendix~\ref{sec:appendix-qwen4}), which pair paged KV caches with an auxiliary token-level indexer to select top-$k$ historical tokens for attention.
\portal applies the same pool-scoped \texttt{view\_req\_to\_token} table and selective DRAM-to-GPU loading to the sparse-attention indexer: invisible tokens are excluded from both the indexer's top-$k$ candidate selection and the subsequent sparse attention computation, while preserving canonical prefix matching and CUDA-Graph decoding.

%% file: Sections/06_evaluation_v3.tex
\section{Evaluation}
\label{sec:eval}

We evaluate \portal across full-attention and hybrid models against our design requirements and goals (\textbf{R1--R3}): task effectiveness and prefix reuse across context policies (\S\ref{sec:eval-accuracy}), end-to-end online serving latency, throughput, and cache stability (\S\ref{sec:eval-serving}), ablation studies and workload sensitivity (\S\ref{sec:eval-breakdown}), and kernel and view-execution overhead (\S\ref{sec:eval-micro}).

\subsection{Experimental Setup}
\label{sec:eval-setup}

\textbf{Models and hardware.}
We evaluate four open-weight models spanning pure full-attention and hybrid architectures: \textbf{Qwen3-Coder-30B-A3B}~\cite{qwen3technicalreport}, a full-attention MoE model, alongside three hybrid models---\textbf{Qwen3.8-27B-FP8}~\cite{qwen2026qwen38} and \textbf{Qwen3-Coder-Next}~\cite{cao2026qwencodernext} using GDN, and \textbf{Kimi-Linear-48B-A3B} using KDA~\cite{kimiteam2025kimi} (Appendix~\ref{sec:appendix-qwen4} further evaluates \textbf{Qwen4-35B-A3B-FP8}~\cite{qwen4-35ba3b}). All serving experiments run at $TP=4$ on four NVLink-connected NVIDIA H100 80\,GB GPUs with 2.0\,TiB of host DRAM and a 24\,GB HiCache L2 pinned pool.

\textbf{Systems and baselines.}
\portal, \textit{Full}, and \textit{Reprefill} build on SGLang~0.5.22 over Python~3.12.3, PyTorch~2.14.1, CUDA~13.0, sglang-kernel~0.4.9, FlashInfer~0.7.1, and Triton~3.8.0, using physical page size $P=64$, FA3, \texttt{UnifiedRadixCache}, HiCache L2, and Decode CUDA Graphs by default. \textit{Full} executes unmodified canonical histories $H_t$ with all tokens visible, whereas \textit{Reprefill} physically removes hidden spans from the prompt and re-prefills the truncated context through native SGLang. For comparison with \textbf{AKV}~\cite{fu2026cacheengineeringagents}, we run official \texttt{akv-system~0.1.0} on \texttt{SGLang~0.5.20+akv} under identical hardware settings; because AKV restricts KV storage to $P=1$ in HBM-only memory without HiCache L2 or hybrid-model support, \S\ref{sec:eval-serving} also evaluates matching $P=1$ HBM-only configurations of \textit{Reprefill} and \portal. To isolate each design, we evaluate three variants: \textbf{\portal~\texttt{w/o Sched}} retains two-color prefix matching, persistent view execution, and visibility-aware cache reclamation under SGLang's native longest-prefix scheduler; \textbf{\portal~\texttt{w/o Cache}} disables visibility-aware sparse loading and hidden page eviction while keeping sparse-aware scheduling; and \textbf{\portal~\texttt{w/o Cache\&Sched}} disables both cache reclamation and scheduler adaptation, retaining only two-color prefix matching and token-level view execution (\S\ref{tokenlevel_attention_and_incremental_decoding}).

\textbf{Workloads and metrics.}
We evaluate task effectiveness and cache reuse on SWE-bench Lite and Verified~\cite{jimenez2024swebench} (\textit{swe-bench-mini}) under three policies---\textit{Full}, \textit{Delete} (hiding tool outputs older than the latest three rounds), and \textit{Headroom}~\cite{headroom2026}---as well as on $\tau^2$-bench dual-control tasks~\cite{barres2025tau2bench} and AppWorld coding tasks~\cite{trivedi2024appworld} under unified \textit{Headroom} policy. To complement these selective pruning (\textbf{O1}) workloads, we evaluate dynamic context restore (\textbf{O2}) on asynchronous tool-use sessions from AsyncTool~\cite{shi2026asynctool}. All systems execute identical agent loops and context policy decisions.

For online serving, we replay two multi-turn trajectories on Qwen3-Coder-30B and Qwen3.8-27B-FP8: a 1,063-turn, 94K-token repository trace (56\% average hidden context) and a 245-turn, 36K-token SWE-bench trace (14\% average hidden context). Offline benchmarks report task pass rate (or F1 on AsyncTool), cache hit rate (CHR) over visible prompt tokens ($\sum_j v_j$), and uncached prefill tokens. Online serving measures replay wall time, output throughput, mean TTFT, normalized E2E latency, visible prompt token source breakdown (direct HBM hits, DRAM H2D reloads, and GPU recomputation), average decode batch size, and radix tree node count. Microbenchmarks report sparse FA3 kernel speedup and single-request ($bs=1$) TTFT and decode TPOT.

\subsection{Task Effectiveness and Prefix Reuse}
\label{sec:eval-accuracy}

\textbf{Task Accuracy and Cache Hit Rate.}
Tables~\ref{tab:akv_results} and~\ref{tab:tau2_appworld} (with four-model SWE-bench results in Appendix~\ref{sec:appendix-swebench}) evaluate task quality and CHR across selective pruning (\textbf{O1}) and restore (\textbf{O2}) benchmarks. Physically deleting or re-inserting historical spans in \textit{Reprefill} breaks prefix continuity, dropping CHR by 6--14 percentage points across workloads. By decoupling turn-level visibility $V_t$ from canonical storage $H_t$ in the two-color radix tree, \portal restores near \textit{Full} cache reuse. Meanwhile, \portal maintains task effectiveness comparable to \textit{Reprefill} across benchmarks, while outperforming AKV in both pass rate and CHR.

\input{Tables/akv_result}

\input{Tables/tau2_appworld_result}

\textbf{Prefill Computation Savings.}
Preserving canonical prefix hits translates directly into reduced prefill work. Across all four models on SWE-bench Verified, \portal cuts uncached prefill tokens by 66.8\%--86.0\% under \textit{Headroom} and 63.3\%--72.6\% under \textit{Delete}, eliminating the repeated suffix recomputation that \textit{Reprefill} incurs after every historical edit.

\begin{figure}[t]
  \centering
  \begin{subfigure}[t]{0.48\columnwidth}
    \includegraphics[width=\linewidth]{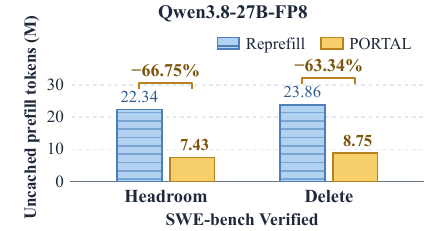}
  \end{subfigure}\hfill
  \begin{subfigure}[t]{0.48\columnwidth}
    \includegraphics[width=\linewidth]{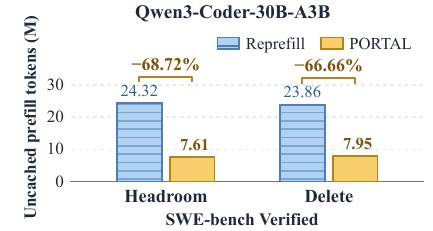}
  \end{subfigure}
  \begin{subfigure}[t]{0.48\columnwidth}
    \includegraphics[width=\linewidth]{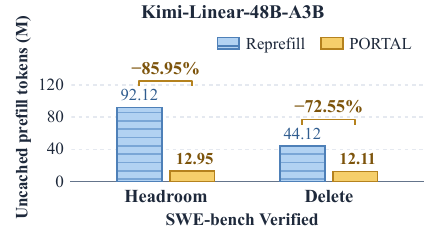}
  \end{subfigure}
  \begin{subfigure}[t]{0.48\columnwidth}
    \includegraphics[width=\linewidth]{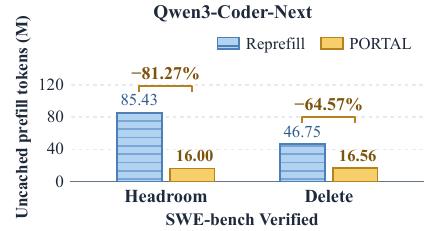}
  \end{subfigure}
  \caption{Prefill token savings on SWE-bench Verified.}
  \label{fig:qwen-prefill-tokens}
\end{figure}

\subsection{Online Serving Performance}
\label{sec:eval-serving}

\begin{figure*}[t]
  \centering
  \includegraphics[width=\textwidth]{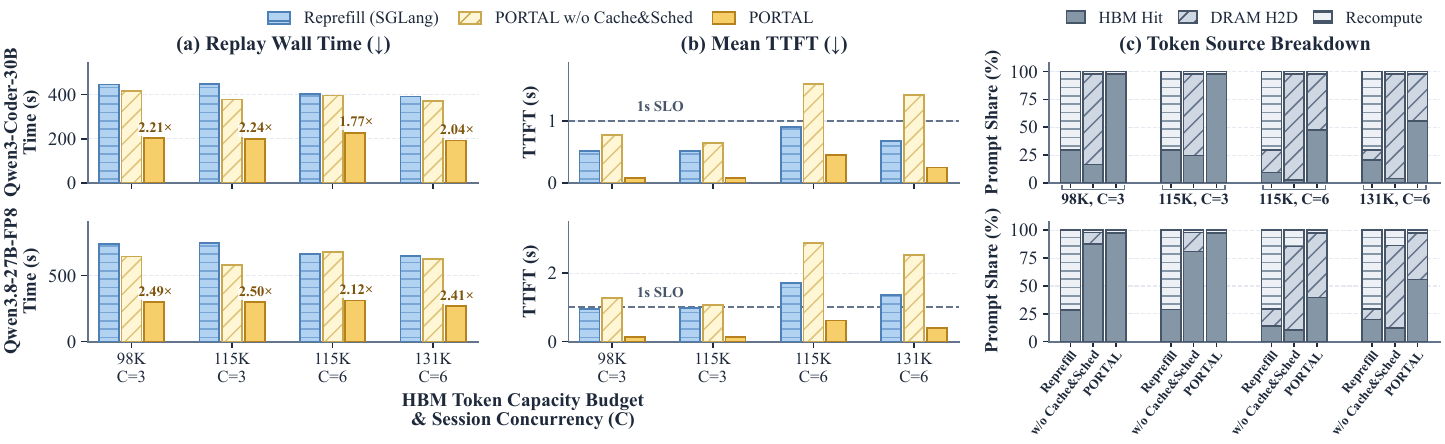}
  \caption{\textbf{Long-context serving on the 94K repository trace.} Replay wall time, mean TTFT, and visible prompt token source breakdown across direct HBM hits, DRAM H2D reloads, and GPU recomputation over HBM budgets and session concurrencies on Qwen3-Coder-30B and Qwen3.8-27B-FP8.}
  \label{fig:e2e-94k}
\end{figure*}

\textbf{Long-Context Serving and HBM Residency.}
On the 94K repository trace (Figure~\ref{fig:e2e-94k}), \portal achieves $1.77\times$--$2.24\times$ and $2.12\times$--$2.50\times$ replay speedups over \textit{Reprefill} on Qwen3-Coder-30B and Qwen3.8-27B-FP8, keeping mean TTFT well below 1.0\,s across all concurrencies. Panel~(c) reveals why prefix matching alone is insufficient. While \textit{Reprefill} recomputes $\sim$71\% of visible prompt tokens on the GPU, naive prefix reuse (\portal~\texttt{w/o Cache\&Sched}) suffers even worse TTFT at high concurrency ($C=6$): unfreed hidden KV pages occupy HBM and evict active visible prefixes to host DRAM, forcing 74\%--95\% of visible tokens to stall on H2D reloads. By reclaiming hidden interior pages into $-1$ and skipping hidden DRAM loads, \portal keeps hot visible working sets resident in HBM---sustaining 98\% direct HBM hits at $C=3$ and 40\%--56\% even when $C=6$ exceeds HBM capacity.

\begin{figure}[t]
  \centering
  \includegraphics[width=\columnwidth]{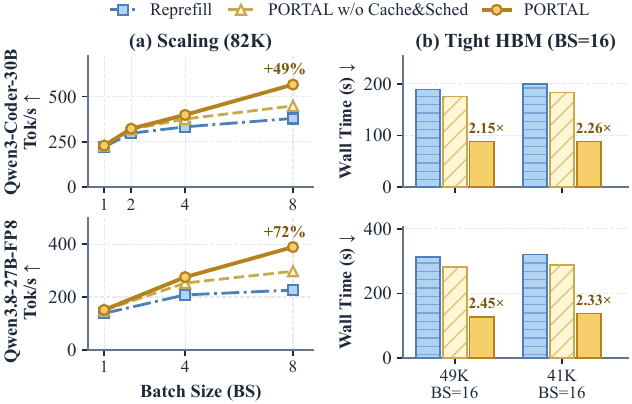}
  \caption{Concurrency scaling and tight-HBM contention.}
  \label{fig:e2e-36k}
\end{figure}

\textbf{Concurrency Scaling under Tight HBM.}
Figure~\ref{fig:e2e-36k} evaluates the 36K SWE-bench trace, where only 14\% of context is hidden and every masked turn produces mixed pages. At 82K HBM (Panel~a), \portal improves output throughput by 49\%--72\% over \textit{Reprefill} and by 26\%--31\% over \portal~\texttt{w/o Cache\&Sched}. Under tighter HBM budgets at batch size~16 (Panel~b), both baselines suffer severe head-of-line blocking that drops the average decode batch size to near~1. In contrast, \portal reclaims hidden pages and backfills waiting requests to maintain an average decode batch size of 3.2--3.6, cutting normalized latency in half and achieving $2.15\times$--$2.45\times$ faster replay.

\begin{figure}[t]
  \centering
  \includegraphics[width=\columnwidth]{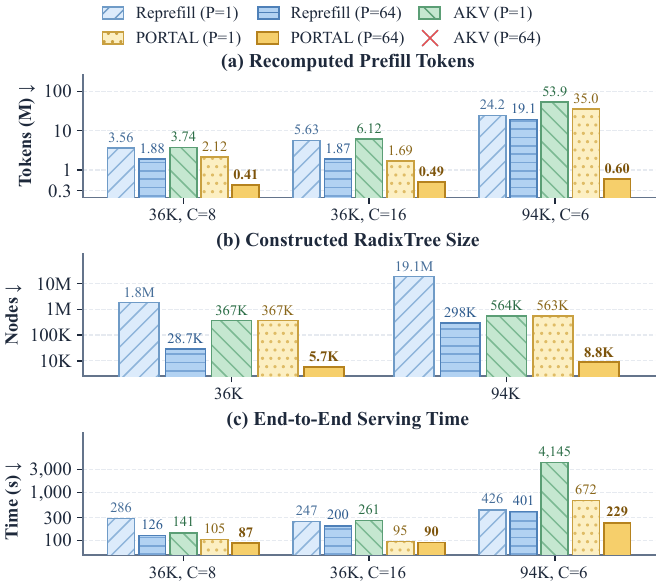}
  \caption{\textbf{Comparison with AKV and Reprefill.} Recomputed prefill tokens, radix-tree size, and replay wall time on Qwen3-Coder-30B across 36K and 94K traces.}
  \label{fig:vs-akv}
\end{figure}

\textbf{Comparison with AKV.}
Figure~\ref{fig:vs-akv} compares \portal against AKV and \textit{Reprefill} on Qwen3-Coder-30B. Under AKV's required $P=1$, HBM-only setting, \portal already runs $1.35\times$--$6.16\times$ faster (Panel~c), as AKV's per-turn eviction breaks prefix continuity and triggers massive prefill recomputation (Panel~a). Moreover, $P=1$ token-level indexing bloats AKV's and forked \textit{Reprefill}'s radix trees to hundreds of thousands or millions of nodes (Panel~b). Decoupling token-level logical views from $P=64$ physical pages with HiCache L2 shrinks \portal's radix tree by 98.4\% and achieves $1.62\times$--$18.12\times$ end-to-end speedups over AKV.

\begin{figure}[tb]
  \centering
  \includegraphics[width=\columnwidth]{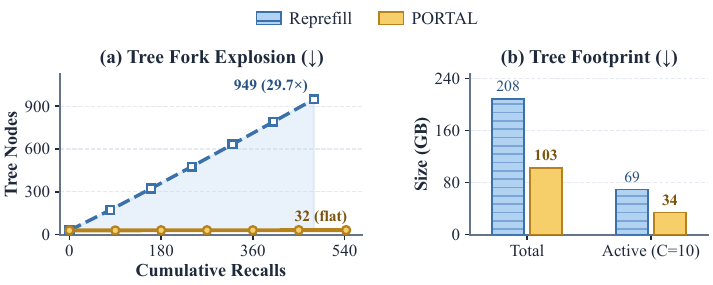}
  \caption{\textbf{Cache stability under context recall.} Radix-tree growth and cache footprint across repeated \textbf{O2} recalls on AsyncTool.}
  \label{fig:asynctool-recall}
\end{figure}

\textbf{Cache Stability under Context Recall.}
Figure~\ref{fig:asynctool-recall} tracks index growth under repeated \textbf{O2} restores on AsyncTool. Restoring pruned spans in \textit{Reprefill} shifts subsequent token positions and repeatedly forks new radix branches. In contrast, \portal reloads recalled DRAM pages into existing $-1$ virtual slots along a single canonical path, cutting both total and active cache footprints by half.

\subsection{Design Breakdown and Sensitivity}
\label{sec:eval-breakdown}

\begin{figure}[t]
  \centering
  \includegraphics[width=\columnwidth]{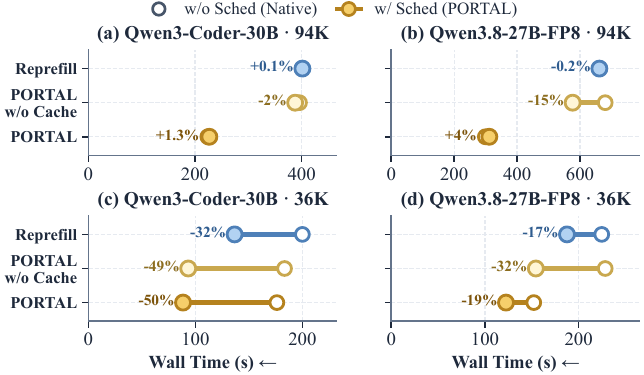}
  \caption{Cache and scheduling ablation.}
  \label{fig:ablation-orthogonal}
\end{figure}

\textbf{Cache Reclamation and Sparse Scheduling.}
Figure~\ref{fig:ablation-orthogonal} isolates visibility-aware caching and sparse-aware scheduling. On the uniform length 94K workload (Panels~a--b), preserving prefixes without reclamation (\portal~\texttt{w/o Cache\&Sched}) pins hidden pages in HBM, influencing decode batch size and offering no wall-time gain over \textit{Reprefill}; enabling hidden-page reclamation (\portal~\texttt{w/o Sched}) triples decode concurrency and cuts replay time by 43\%--56\%. Adding sparse-aware scheduling addresses the scheduling side effects of $-1$ interior holes: counting resident tokens across holes improves HBM hit ranking and lowers median TTFT on 94K, while backfilling reclaimed HBM under variable-length 36K contention (Panels~c--d) eliminates head-of-line blocking and cuts wall time by an additional 19\%--50\%. Cache reclamation thus frees GPU memory, while sparse scheduling converts that headroom into higher HBM hits and concurrency.

\begin{figure}[t]
  \centering
  \includegraphics[width=\columnwidth]{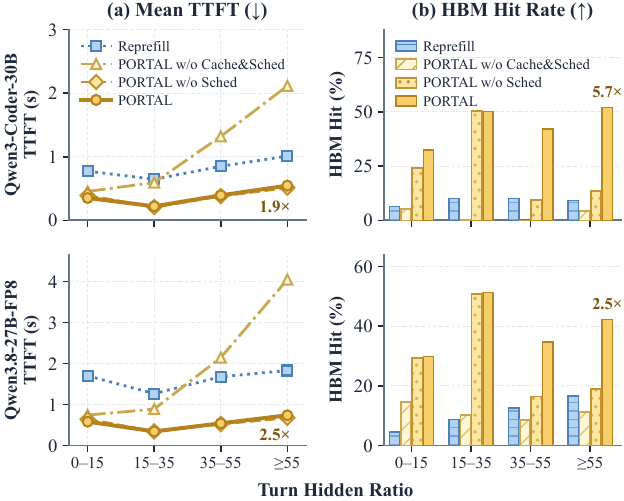}
  \caption{Impact of hidden context ratio. 
  }
  \label{fig:sens-hidden}
\end{figure}

\textbf{Sensitivity to Hidden Context Ratio.}
Figure~\ref{fig:sens-hidden} shows performance across hidden-context ratios on the 94K trace. As more context is hidden, \portal's advantage widens: without reclamation (\portal~\texttt{w/o Cache\&Sched}), hidden pages crowd out hot visible prefixes in HBM, while without sparse scheduling (\portal~\texttt{w/o Sched}), interior $-1$ holes mislead native longest-prefix ranking once hiding exceeds 35\%. Combining both mechanisms keeps visible HBM hit rates high across all settings, cutting mean TTFT by $1.9\times$--$2.5\times$ over \textit{Reprefill} at $\ge$55\% hiding.

\begin{figure}[t]
  \centering
  \includegraphics[width=\columnwidth]{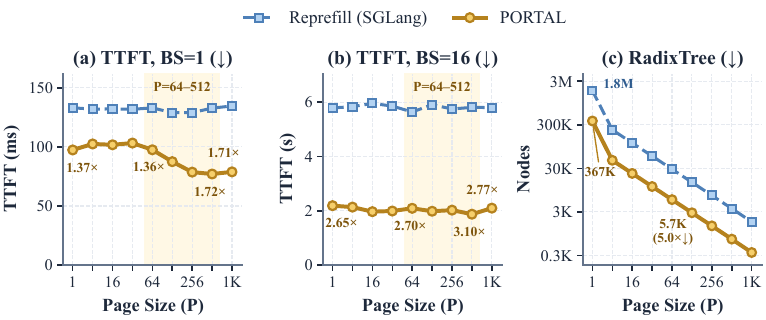}
  \caption{\textbf{Sensitivity to physical KV page size.} Mean TTFT ($BS=1$ and $BS=16$) and radix-tree size from $P=1$ to $1{,}024$ on Qwen3-Coder-30B.}
  \label{fig:sens-pagesize}
\end{figure}

\textbf{Sensitivity to Physical Page Size.}
Figure~\ref{fig:sens-pagesize} sweeps physical page size from $P=1$ to $1{,}024$ on the tight-HBM 36K workload. \portal reduces mean TTFT by $2.65\times$--$3.10\times$ at $BS=16$ and maintains $5\times$ fewer radix tree nodes than \textit{Reprefill} across all page sizes. Smaller pages ($P=1$) incur higher radix tree and DMA metadata overhead, whereas larger pages ($P=1{,}024$) produce more unreclaimable mixed pages.

\subsection{Execution Overhead and Microbenchmarks}
\label{sec:eval-micro}

\begin{figure}[tb]
  \centering
  \includegraphics[width=\columnwidth]{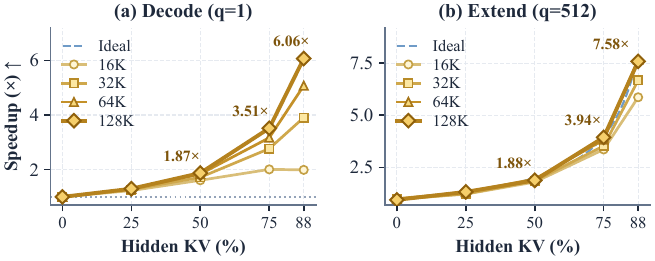}
  \caption{\textbf{FA3 sparse-attention kernel speedup.} Speedup over full-context FA3 for Decode ($q=1$) and Extend ($q=512$) across hidden KV ratios.}
  \label{fig:micro-fa3}
\end{figure}

\input{Tables/bs1_latency}

\textbf{Sparse FA3 Kernel Speedup.}
Figure~\ref{fig:micro-fa3} benchmarks FA3 attention across 16K--128K contexts for decoding ($q=1$) and incremental prefill (\texttt{Extend}, $q=512$). At 0\% hiding, \portal matches native FA3 with no indexing penalty; as the hidden ratio increases, reading only visible physical slots skips masked KV blocks and scales speedup closely with the ideal reduction in attended tokens.

\textbf{Single-Request Latency and View Overhead.}
Table~\ref{tab:bs1-latency} isolates execution-path overhead at $bs=1$ on the 36K trace without queueing or eviction. Materializing \texttt{view\_req\_to\_token} once at turn boundaries and updating it alongside \texttt{req\_to\_token} inside pre-captured CUDA Graphs keeps decode TPOT within 0.3\%--0.5\% ($+0.01$--$0.03$\,ms) of native SGLang across full-attention and hybrid models, while canonical prefix reuse cuts mean TTFT by 32.6\%--47.2\%.

%% file: Tables/akv_result.tex

\begin{table}[t]
\centering
\caption{Policy-Execution results on Qwen3-Coder-30B.}
\label{tab:akv_results}
\footnotesize
\setlength{\tabcolsep}{4pt}
\renewcommand{\arraystretch}{1.0}
\begin{tabular}{@{}lllr@{}}
\toprule
\textbf{Dataset} & \textbf{Method} & \textbf{Pass $\uparrow$} & \textbf{CHR $\uparrow$} \\
\midrule
\multirow{5}{*}{\shortstack[l]{SWE-bench Lite}}
& \textcolor{gray}{Full} & \textcolor{gray}{28.62} & \textcolor{gray}{98.35} \\
& Delete-AKV & 27.66\textsubscript{\textcolor{softgreen}{-0.96}} & 96.99 \\
& Delete-PORTAL & 27.95\textsubscript{\textcolor{softgreen}{-0.67}} & 97.22 \\

& Headroom-AKV & 30.00\textsubscript{\textcolor{softred}{+1.38}} & 97.68 \\
& Headroom-PORTAL & 31.21\textsubscript{\textcolor{softred}{+2.59}} & 98.28 \\
\midrule

\multirow{5}{*}{\shortstack[l]{SWE-bench Verified}}
& \textcolor{gray}{Full} & \textcolor{gray}{36.60} & \textcolor{gray}{98.30} \\
& Delete-AKV & 33.20\textsubscript{\textcolor{softgreen}{-3.40}} & 97.02 \\
& Delete-PORTAL & 34.40\textsubscript{\textcolor{softgreen}{-2.20}} & 98.33 \\

& Headroom-AKV & 35.00\textsubscript{\textcolor{softgreen}{-1.60}} & 97.70 \\
& Headroom-PORTAL & 38.80\textsubscript{\textcolor{softred}{+2.20}} & 98.27 \\
\bottomrule
\end{tabular}
\end{table}

%% file: Tables/tau2_appworld_result.tex

\begin{table}[t]
\centering
\caption{Task effectiveness and cache hit rate (CHR) on $\tau^2$-bench, AppWorld, and AsyncTool.}
\label{tab:tau2_appworld}
\footnotesize
\setlength{\tabcolsep}{0pt}
\renewcommand{\arraystretch}{1.08}
\begin{tabular*}{\columnwidth}{@{}>{\raggedright\arraybackslash}p{2.34cm}@{\hspace{6pt}}>{\raggedright\arraybackslash}p{1.16cm}@{\extracolsep{\fill}}cccc@{\extracolsep{0pt}}}
\toprule
\multirow{2}{*}{\textbf{Model}} & \multirow{2}{*}{\textbf{Method}}
  & \multicolumn{2}{c}{\textbf{$\tau^2$-bench}}
  & \multicolumn{2}{c}{\textbf{AppWorld}} \\
\cmidrule(lr){3-4}\cmidrule(l){5-6}
  & & Pass $\uparrow$ & CHR $\uparrow$ & Pass $\uparrow$ & CHR $\uparrow$ \\
\midrule
\multirow{3}{*}{Qwen3.8-27B-FP8}
  & \textcolor{gray}{Full} & \textcolor{gray}{42.09} & \textcolor{gray}{92.35} & \textcolor{gray}{72.62} & \textcolor{gray}{90.43} \\
  & Reprefill & 37.05 & 88.69 & 70.83 & 82.00 \\
  & \portal   & 41.37 & 92.74 & 69.64 & 90.94 \\
\midrule[0.25pt]
\multirow{4}{*}{Qwen3-Coder-30B}
  & \textcolor{gray}{Full} & \textcolor{gray}{29.50} & \textcolor{gray}{89.70} & \textcolor{gray}{16.07} & \textcolor{gray}{91.87} \\
  & AKV       & 26.62 & 84.51 & 15.48 & 84.76 \\
  & Reprefill & 24.10 & 86.00 & 14.88 & 77.99 \\
  & \portal   & 26.98 & 90.84 & 16.67 & 91.57 \\
\midrule
\end{tabular*}\par\nointerlineskip
\begin{tabular*}{\columnwidth}{@{}>{\raggedright\arraybackslash}p{2.25cm}@{\hspace{6pt}}>{\raggedright\arraybackslash}p{1.15cm}@{\extracolsep{\fill}}ccc@{\extracolsep{0pt}}}
\addlinespace[2pt]
\multicolumn{2}{@{}l}{\textbf{AsyncTool}~\textcolor{black!65}{(Recall)}} & Func F1 $\uparrow$ & Param F1 $\uparrow$ & CHR $\uparrow$ \\
\midrule[0.35pt]
\multirow{3}{*}{Qwen3-Coder-30B}
  & \textcolor{gray}{Full} & \textcolor{gray}{86.61} & \textcolor{gray}{78.58} & \textcolor{gray}{94.52} \\
  & Reprefill & 84.36 & 76.33 & 83.24 \\
  & \portal   & 85.36 & 77.98 & 94.41 \\
\bottomrule
\end{tabular*}
\end{table}

%% file: Tables/bs1_latency.tex

\begin{table}[t]
\centering
\caption{\textbf{Single-Request Latency.} Mean TTFT and decode TPOT at $bs=1$ on the 36K SWE-bench trace (82K HBM budget, $TP=4$).}
\label{tab:bs1-latency}
\footnotesize
\setlength{\tabcolsep}{4.2pt}
\renewcommand{\arraystretch}{1.06}
\begin{tabular}{@{}llrr@{}}
\toprule
\textbf{Model} & \textbf{Method} & \textbf{TTFT (ms) $\downarrow$} & \textbf{TPOT (ms) $\downarrow$} \\
\midrule
\multirow{2}{*}{Qwen3-Coder-30B}
  & Reprefill & 126.6 & 3.63 \\
  & \portal & 85.3 & 3.64 \\
\cmidrule(l){2-4}
\multirow{2}{*}{Qwen3.8-27B-FP8}
  & Reprefill & 265.5 & 5.68 \\
  & \portal & 140.3 & 5.71 \\
\bottomrule
\end{tabular}
\end{table}

%% file: Sections/07_related_work.tex
\section{Related Work}

\textbf{Agent Context Management.}
MemGPT~\cite{packer2023memgpt} manages context through a hierarchical memory system, while Headroom~\cite{headroom2026} and LangChain~\cite{langchain2026middleware} provide context compression and editing mechanisms. The Complexity Trap~\cite{lindenbauer2025complexitytrap} compares observation masking with summarization, AgentDiet~\cite{xiao2025agentdiet} removes redundant trajectory content, and AgentFold~\cite{ye2025agentfold} learns to consolidate agent history at multiple scales. Unlike these context management policies, \portal does not determine which information to retain, hide, or compress. Instead, \portal operates at the inference-serving layer and is orthogonal to these policies, supporting their context hiding and recall operations for efficient cache reuse.

\textbf{KV Cache Management and Reuse.} PagedAttention~\cite{kwon2023efficient} manages KV allocation, while RadixAttention~\cite{zheng2024sglang} enables prefix sharing. Tail-Replay and SuffixReplay~\cite{liu2026tailreplay,liu2026suffixreplay} enable fine-grained prefix reuse in hybrid LLMs by reconstructing approximate recurrent states through bounded suffix replay. Pensieve, CachedAttention, and LMCache~\cite{yu2023pensieve,gao2024cachedattention,liu2025lmcache} extend KV reuse across requests and memory tiers, with CachedAttention also supporting context truncation. CacheBlend and CacheSlide~\cite{yao2024cacheblend,liu2026cacheslide} reuse KV across modified contexts, while Continuum~\cite{li2025continuum} retains states across tool calls. Contexture~\cite{hong2026contexture} coordinates context removal with cache pressure but requires suffix re-prefilling. AKV~\cite{fu2026cacheengineeringagents} represents context operations as \texttt{drop}/\texttt{repos} nodes in its radix tree, potentially creating separate branches for different operation histories, and supports active-request eviction and state reconstruction. In contrast, \portal separates context visibility from canonical cache identity, preserving prefix reuse across hiding and recall without creating additional branches for different visibility histories, supporting efficient inference serving across both full-attention and hybrid models.

\textbf{Sparse Attention and Efficient Execution.} H$_2$O~\cite{zhang2023h2o} retains KV based on attention statistics, Quest~\cite{tang2024quest} performs query-aware page selection, RelaxKV~\cite{qi2026relaxkv} uses query-guided sparse attention for selective KV recomputation, and MInference~\cite{jiang2024minference} exploits sparse attention patterns. InfiniGen and ShadowKV~\cite{lee2024infinigen,sun2024shadowkv} combine selective KV access with offloading. Unlike these model-driven approaches, \portal follows policy-defined visible intervals, including boundaries within physical pages, while preserving hidden states for recall. Building on efficient attention infrastructure~\cite{shah2024flashattention3,ye2025flashinfer}, \portal supports token-level visibility without attention-kernel modifications, integrating sparse access with cache reuse and CUDA Graph decoding.

\textbf{Networked AI and State Reuse.}
Recent networked AI paradigms co-optimize computation, communication, and memory across distributed tiers~\cite{fan2026cbm}.
AI Flow~\cite{an2026aiflow,shao2026aiflow} coordinates multi-scale models with aligned features across device-edge-cloud hierarchies, while GenTrans~\cite{chen2026generativetransmission} reuses cross-clip and runtime states to reduce bandwidth and compute overhead.
\portal applies a similar state-reuse principle to multi-turn, tool-using LLM agent serving~\cite{chen2025toollearning}, decoupling context visibility from prefix caching and tiered KV cache management.

%% file: Sections/08_conclusion.tex
\section{Conclusion}

We presented \portal, a serving interface and high-performance prefix-caching system that decouples agent context management from prefix-cache reuse. By natively supporting a stateless, token-level \textit{visibility control} primitive alongside existing context operations, \portal lets agent harnesses dynamically hide and restore historical tokens without modifying the prompt, while preserving high KV cache reuse, low GPU memory overhead, and fast execution across full-attention and hybrid models. Evaluations across diverse agent benchmarks and multi-turn serving traces show that \portal sustains $\sim$98\% cache hit rates, cuts uncached prefill by up to 86.0\%, and delivers up to 2.45$\times$ speedup over re-prefill (18.12$\times$ over AKV), empowering harness designers to build more flexible and effective context policies without prefix-caching constraints.

%% file: Sections/09_appendix.tex
\appendix
\section{Additional Design Details and Analysis}
\label{sec:appendix}

\subsection{Commercial API Prefix-Cache Pricing}
\label{sec:appendix-pricing}

Table~\ref{tab:cache_pricing} summarizes cached versus uncached input-token pricing across major commercial LLM API providers (\S\ref{sec:prefix-caching}).

\input{Tables/token_api_price}

\subsection{Detailed SWE-bench Results}
\label{sec:appendix-swebench}

\input{Tables/ours_result}

Table~\ref{tab:swebench_results} reports the per-model pass rates and cache hit rates for the SWE-bench experiments in \S\ref{sec:eval-accuracy}.

\subsection{End-to-End Execution Workflow}
\label{sec:appendix-alg}

Algorithm~\ref{alg:portal-lifecycle} summarizes \portal's request lifecycle across turn-level admission, continuous-batching decoding, and completion in \S\ref{sec:protocol}--\S\ref{sec:implementation}. Prefix matching caps $n \le L_t - 2$ so the final prompt token produces first-token logits without overwriting cached \texttt{white} KV, sets $s_t = -1$ when no ordinary turn precedes visibility control, and subdivides multi-page radix edges only at $P$-token visibility transitions without forking new branches.

\begin{algorithm}[h]
\caption{\portal End-to-End Serving Workflow}
\label{alg:portal-lifecycle}
\scriptsize
\begin{algorithmic}[1]
\Statex \textbf{Input:} Request $r$ with $H_t, V_t, s_t$, $L_t{=}|H_t|$; decode batch $B$; page size $P$
\vspace{2pt}
\Procedure{AdmitAndPrefill}{$r, H_t, V_t, s_t$} \Comment{Once per turn}
  \If{$V_t = \bot$} \Comment{Ordinary path}
    \State $n \gets$ match \texttt{white} prefix; load pages to \texttt{req\_to\_token}$[r]$
    \State Allocate slots; prefill $(n, L_t{-}1]$ unmasked to \texttt{req\_to\_token}$[r]$
  \Else \Comment{Visibility-controlled path}
    \State $n \gets$ match \texttt{white} on $[0, s_t]$ then \texttt{black} on $(s_t, L_t{-}1]$
    \State Load visible/mixed pages to \texttt{req\_to\_token}$[r]$; mark hidden $-1$
    \State Allocate slots for $(n, L_t{-}1]$ via Tier-1/Tier-2 eviction
    \If{$n < s_t$} prefill $(n, s_t]$ unmasked to \texttt{req\_to\_token}$[r]$ \EndIf
    \State $m \gets \max\{n, s_t\}$; prefill $(m, L_t{-}1]$ under $V_t$ to \texttt{req\_to\_token}$[r]$
    \State Compact visible slots of \texttt{req\_to\_token}$[r]$ to \texttt{view\_req\_to\_token}$[r]$
  \EndIf
  \State $B \gets B \cup \{r\}$
\EndProcedure
\vspace{2pt}
\Procedure{DecodeStep}{$B$} \Comment{Per decode step on GPU}
  \ForAll{$r \in B$ \textbf{in parallel}}
    \State Allocate slot $p_{\text{new}}$; append $p_{\text{new}}$ to \texttt{req\_to\_token}$[r]$
    \If{$r$ uses visibility control} append $p_{\text{new}}$ to \texttt{view\_req\_to\_token}$[r]$ \EndIf
  \EndFor
  \State $\texttt{FA3\_page\_size} \gets 1$ \textbf{if} $B$ has mixed pages \textbf{else} $P$
  \State Gather \texttt{view\_req\_to\_token} or \texttt{req\_to\_token} into FA3 page table
  \State Replay unified CUDA Graph at \texttt{FA3\_page\_size}
\EndProcedure
\vspace{2pt}
\Procedure{FinalizeRequest}{$r$} \Comment{Upon turn completion}
  \State $B \gets B \setminus \{r\}$; commit $P$-token pages from \texttt{req\_to\_token}$[r]$ to tree
  \State Schedule async DRAM backup, release locks, and free row $r$
\EndProcedure
\end{algorithmic}
\end{algorithm}

\begin{figure}[h]
  \centering
  \includegraphics[width=\columnwidth]{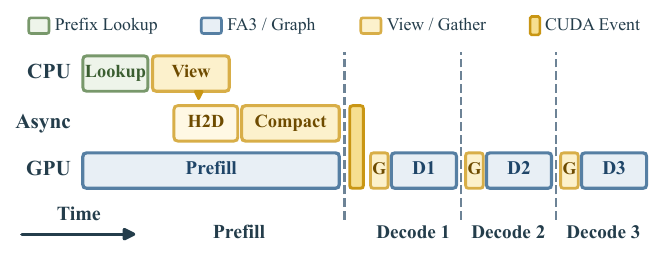}
  \caption{\textbf{Asynchronous overlap of view materialization with prefill.} \portal builds \texttt{view\_req\_to\_token} once at the prefill-to-decode boundary, overlapping CPU enqueue, H2D span upload, and compaction with GPU prefill behind a CUDA event. Subsequent decode steps \texttt{D1}--\texttt{D3} reuse the materialized view directly without CPU or async view maintenance, running only a fused GPU gather \texttt{G} before CUDA Graph replay.}
  \label{fig:appendix-view-overlap}
\end{figure}

\textbf{Asynchronous Overlap with Prefill.}
Figure~\ref{fig:appendix-view-overlap} illustrates how \portal hides view construction behind GPU prefill under SGLang's overlap scheduler. While the GPU executes prefill forward, the CPU scheduler thread invokes \texttt{materialize\_turn\_views} once at the prefill-to-decode boundary, issuing a non-blocking H2D upload of the visible span descriptors and a Triton compaction kernel on the async stream to populate \texttt{view\_req\_to\_token} from \texttt{req\_to\_token}. On a 94K-token context with 12 visible spans, this one-time CPU enqueue averages $102.1\,\mu\text{s}$, accounting for less than $0.15\%$ of prefill latency, and completes asynchronously behind a CUDA event before the first decode step. Once materialized, the view is reused across all subsequent decode steps with zero CPU or async view maintenance, leaving only a lightweight fused GPU page-table gather before CUDA Graph replay.

\subsection{Prefill and State Management for Hybrid Models}
\label{sec:appendix-hybrid}

Expanding on \S\ref{sec:implementation}, \portal coordinates prefix lookup, prefill, and cache reclamation across heterogeneous state components in hybrid models that interleave full-attention layers with linear or recurrent layers such as GDN, KDA, and Mamba.

\textbf{Joint Two-Component Prefix Lookup and Loading.}
In SGLang's \textit{UnifiedRadixCache}, each radix-tree node pairs $P$-token paged KV caches in \textit{FullComponent} with fixed-size recurrent checkpoints in \textit{MambaComponent} that store the temporal state and sliding convolution window. During two-color prefix lookup, \portal resolves the matched boundary $n$ to the deepest page-aligned prefix along the deterministic color path that holds \textit{both} recoverable \textit{FullComponent} pages in HBM or DRAM and a valid \textit{MambaComponent} checkpoint. On admission, \textit{FullComponent} performs visibility-aware sparse loading over $[0, n]$ by transferring only visible and mixed $P$-token pages into GPU HBM while filling $-1$ in \texttt{req\_to\_token} for skipped fully invisible pages, whereas \textit{MambaComponent} restores only the single compact checkpoint at boundary $n$ summarizing $[0, n]$.

\textbf{Prefill Execution and Page-Aligned Co-Commit.}
During prefill over the uncached suffix $(n, L_t - 1]$, full-attention and recurrent layers execute over the same canonical token sequence with decoupled state semantics. Full-attention layers run visibility-masked FA3 attention under $V_t$ at canonical RoPE positions, attending only to visible historical slots where $v_j = 1$ while writing newly computed KV vectors for $(n, L_t - 1]$ into \texttt{req\_to\_token} so any currently hidden span remains recallable later; whenever $n < s_t$, the missed \texttt{white} span $(n, s_t]$ is prefilled unmasked first before switching to $V_t$. Meanwhile, linear and recurrent layers initialize from the restored checkpoint at $n$ and advance sequentially across the canonical suffix $(n, L_t - 1]$, which in multi-turn agent loops typically comprises newly appended visible observations while hidden spans reside in earlier turns up to $n$. Advancing sequentially keeps newly snapshotted \textit{MambaComponent} checkpoints consistent with canonical radix-tree keys, while coloring nodes at $p > s_t$ \texttt{black} isolates visibility-affected trajectories from \texttt{white} ordinary requests. Upon turn completion, \portal commits \textit{FullComponent} KV pages and \textit{MambaComponent} checkpoints together at matching $P$-token boundaries, and restricts Tier-1 and Tier-2 interior HBM eviction to memory-dominant \textit{FullComponent} pages while keeping compact \textit{MambaComponent} checkpoints intact.

\subsection{Generalization to Qwen4-35B-A3B-FP8}
\label{sec:appendix-qwen4}

\input{Tables/appendix_qwen4_result}

\input{Tables/appendix_qwen4_efficiency}

\input{Tables/appendix_extreme_fragmentation}

While sparse-attention models with token-level top-$k$ indexers can consume compacted token-slot views in \texttt{view\_req\_to\_token} directly as described in \S\ref{sec:implementation}, we further adapt and evaluate \portal on block-compressed sparse attention in \textbf{Qwen4-35B-A3B-FP8}~\cite{qwen4-35ba3b} at $P=64$ on SGLang~0.5.22. This 40-layer FP8 MoE hybrid model with 256 experts and top-8 routing combines \textit{both} architectural trends in \S\ref{sec:model-aware-prefix-caching} by interleaving GDN linear-attention layers, managed as in Appendix~\ref{sec:appendix-hybrid}, with Qwen Sparse Attention layers, denoted QSA, in a $3{:}1$ ratio. Each QSA layer pools every $r=16$ consecutive canonical token keys into a compressed block key, selects the top-$k_b$ historical blocks via a lightweight indexer, and expands them together with the unpooled tail back into candidate token slots for sparse attention. To bridge selective DRAM-to-HBM loading and $-1$ hidden holes in \textit{FullComponent} with QSA's two-level block-to-token indexing without modifying core sparse-attention kernels, \portal instantiates the pool-scoped GPU view mechanism of \S\ref{tokenlevel_attention_and_incremental_decoding} and \S\ref{sec:implementation} as paired pool-scoped block- and token-level visibility views materialized once at turn boundaries. Inside unified GDN+QSA CUDA Graphs, a lightweight two-stage Triton filter masks fully hidden $r$-token blocks prior to top-$k_b$ scoring so they never consume indexer budget, and filters hidden tokens from partially visible blocks before gathering visible KV slots from \texttt{req\_to\_token}, while unmasked requests take a zero-overhead scalar bypass.

\textbf{Effectiveness and Replay Efficiency.}
Across SWE-bench Lite/Verified, $\tau^2$-bench, and AppWorld, Table~\ref{tab:appendix-qwen4} shows that \portal eliminates the cache-hit drops of physical prompt truncation while preserving or improving task pass rates across policies. Table~\ref{tab:bs1-latency-qwen4} further confirms strong serving replay efficiency with decode CUDA Graph capture: on the 36K SWE-bench trace, \portal cuts uncached prefill by 79.5\% and lowers mean and P95 TTFT by 38.9\% and 66.6\% with negligible TPOT overhead; under $TP=2$ masked replay, it cuts single-request TTFT by 45.1\% and achieves a $1.44\times$ end-to-end speedup under $C=4$ tight-HBM contention while supporting selective H2D loading and lossless O2 recall.

\subsection{Stress Test under Extreme Context Fragmentation}
\label{sec:appendix-fragmentation}

Real-world agent policies typically hide contiguous tool outputs or conversation rounds spanning hundreds to thousands of tokens, yet fine-grained token pruning or line-level diff masking could carve historical context into highly fragmented spans. To characterize \portal's worst-case behavior and identify potential crossover boundaries against \textit{Reprefill}, Table~\ref{tab:appendix-fragmentation} sweeps visible-hidden span granularity $G$ across four orders of magnitude ($G \in \{16{,}384, \dots, 1\}$, yielding $K = 4$ to $32{,}770$ disjoint visible intervals) on Qwen3-Coder-30B ($TP=4, P=64$).

\subsection{Context Policy Analysis}
\label{sec:context-policy}

\subsubsection{Headroom Policy}
\label{sec:appendix-headroom}

\begin{figure}[t]
  \centering
  \includegraphics[width=\columnwidth]{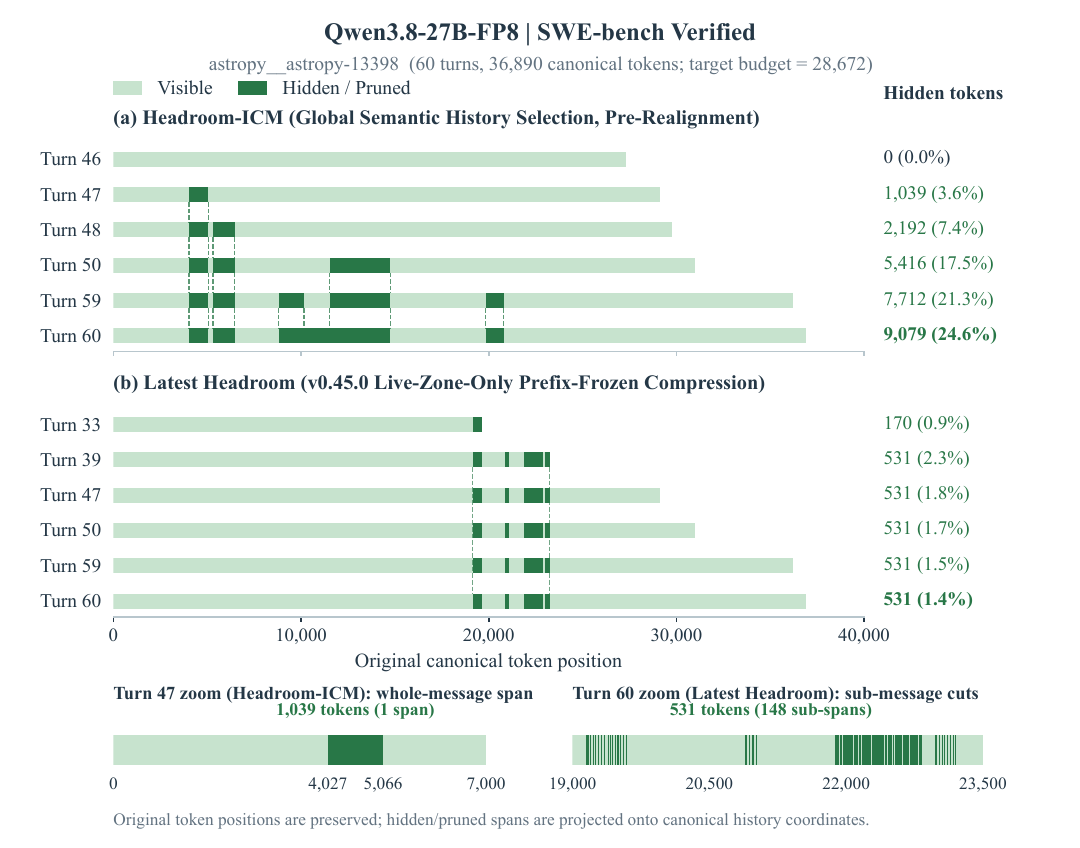}
  \caption{Hidden-token positions under Headroom-ICM versus latest Headroom (\texttt{v0.45.0}) across a 60-turn SWE-bench Verified trajectory on Qwen3.8-27B-FP8.}
  \label{fig:qwen38-hidden-positions}
\end{figure}

In \S\ref{sec:eval-accuracy}, our \textit{Headroom} workload uses \textbf{Headroom-ICM}~\cite{headroom2026}, which scores the full conversation history and prunes low-value messages once the prompt exceeds a token budget ($28{,}672$ tokens). To avoid breaking prefix caches on historical edits, however, the latest upstream Headroom (\texttt{v0.45.0}) removed historical message pruning and restricted compression to \textbf{newly appended outputs} so that the earlier prefix remains unchanged~\cite{headroom2026realignment,headroom2026issue1444}. Figure~\ref{fig:qwen38-hidden-positions} compares which tokens the two versions hide on the same 60-turn SWE-bench Verified trajectory (\texttt{astropy\_\_astropy-13398} on Qwen3.8-27B-FP8, $36{,}890$ tokens in total).

As shown in Figure~\ref{fig:qwen38-hidden-positions}(a), \textbf{Headroom-ICM} keeps the entire prompt visible through Turn~46 so that newly read code and test logs remain intact. Once Turn~47 exceeds the $28{,}672$-token budget, it prunes outdated tool calls and outputs from earlier turns---hiding $9{,}079$ tokens ($24.6\%$) across four contiguous spans by Turn~60 and keeping the visible prompt within $27{,}811$ tokens. By contrast, \textbf{Latest Headroom} (Figure~\ref{fig:qwen38-hidden-positions}(b)) leaves all previously sent messages untouched and only compresses new outputs as they arrive. Because newly read source files and error logs are needed for the current turn, they cannot be compressed right away; by the next turn, they become part of the historical prefix and can no longer be removed even after they become outdated. Consequently, latest Headroom prunes only $531$ tokens ($1.4\%$, scattered across $148$ fine-grained spans in Turns~33--39), leaving $36{,}458$ visible tokens in the prompt by Turn~60.

This contrast illustrates the cost of coupling context management to prefix caching. Under existing text-only serving APIs, pruning earlier spans as in Headroom-ICM breaks prefix continuity (e.g., at token $4{,}027$), invalidating up to $89\%$ of the cached prompt and triggering costly re-prefill---precisely why upstream Headroom gave up historical pruning despite leaving thousands of outdated tokens in the prompt. By decoupling per-turn visibility $V_t$ from the unchanged prompt $H_t$, \portal supports Headroom-ICM's full $24.6\%$ historical pruning while preserving a $97.25\%$ prefix-cache hit rate (Table~\ref{tab:swebench_results}), enabling \textbf{more flexible context policy design} to achieve
better task performance.

%% file: Tables/token_api_price.tex

\begin{table}[h]
    \centering
    \caption{Input token pricing with and without cache hits
    across different LLM API providers. Prices are per million
    input tokens.}
    \label{tab:cache_pricing}
    \footnotesize
    \setlength{\tabcolsep}{3pt}
    \renewcommand{\arraystretch}{1.12}
    \begin{tabular*}{\columnwidth}{@{\extracolsep{\fill}}llrrr@{}}
        \toprule
        \textbf{Provider} & \textbf{Model} & \textbf{Miss} & \textbf{Hit} & \textbf{Saving (\%)} \\
        \midrule
        \multirow{2}{*}{OpenAI}
        & GPT-6 Astra    & 10.00 & 1.00  & 90 \\
        & GPT-6.1 Sol    & 2.00  & 0.10  & 95 \\
        \midrule[0.25pt]
        \multirow{2}{*}{Anthropic}
        & Claude Opus 5.5   & 4.00 & 0.20 & 95 \\
        & Claude Sonnet 5.5 & 2.00 & 0.10 & 95 \\
        \midrule[0.25pt]
        \multirow{2}{*}{Moonshot AI}
        & Kimi K3.1 Pro & 2.00 & 0.20 & 90 \\
        & Kimi K3       & 3.00 & 0.30 & 90 \\
        \midrule[0.25pt]
        \multirow{2}{*}{DeepSeek}
        & V4.1 Flash & 0.30 & 0.006 & 98 \\
        & V4 Pro     & 1.32 & 0.044 & 96.7 \\
        \midrule[0.25pt]
        \multirow{2}{*}{Alibaba Cloud}
        & Qwen-Plus  & 0.80 & 0.16 & 80 \\
        & Qwen-Flash & 0.15 & 0.03 & 80 \\
        \bottomrule
    \end{tabular*}
    \vspace{2pt}
    
    \parbox{\columnwidth}{\raggedright%
        \footnotesize\textcolor{black}{%
        \textit{Note:} Prices are in USD/MTok except Qwen
        (CNY/MTok). Prices are based on listed configurations as of November 25, 2026.}
    }
\end{table}

%% file: Tables/ours_result.tex
\begin{table*}[t]
\centering
\caption{Pass rate and cache hit rate (CHR) on SWE-bench Lite and SWE-bench Verified.}
\label{tab:swebench_results}
\footnotesize
\setlength{\tabcolsep}{0pt}
\renewcommand{\arraystretch}{0.9}
\newcommand{\RRdelta}[3]{\mbox{#1\textsubscript{\textcolor{#2}{#3}}}}
\newcolumntype{R}{>{\kern8pt\raggedright\arraybackslash}l}
\newcolumntype{C}{>{\centering\arraybackslash}p{\dimexpr(\textwidth-.18\textwidth-2\arrayrulewidth)/10\relax}}
\begin{tabular}{@{}>{\raggedright\arraybackslash}p{.18\textwidth}|R C R C R C R C|R C@{}}
\toprule
\multirow{2}{*}{Method}
& \multicolumn{2}{c}{\shortstack{Qwen3-Coder-30B}}
& \multicolumn{2}{c}{\shortstack{Qwen3.8-27B-FP8}}
& \multicolumn{2}{c}{\shortstack{Qwen3-Coder-Next}}
& \multicolumn{2}{c|}{\shortstack{Kimi-Linear-48B}}
& \multicolumn{2}{c}{Avg.} \\
\cmidrule(lr){2-3}\cmidrule(lr){4-5}\cmidrule(lr){6-7}\cmidrule(lr){8-9}\cmidrule(l){10-11}
& Pass $\uparrow$ & CHR $\uparrow$
& Pass $\uparrow$ & CHR $\uparrow$
& Pass $\uparrow$ & CHR $\uparrow$
& Pass $\uparrow$ & CHR $\uparrow$
& Pass $\uparrow$ & CHR $\uparrow$ \\
\midrule
\multicolumn{1}{@{}l|}{Policy-Execution}
& \multicolumn{10}{c@{}}{SWE-bench Lite} \\
\midrule
\textcolor{gray}{Full} & \textcolor{gray}{28.62} & \textcolor{gray}{98.35} & \textcolor{gray}{63.00} & \textcolor{gray}{97.23} & \textcolor{gray}{32.70} & \textcolor{gray}{92.99} & \textcolor{gray}{22.30} & \textcolor{gray}{97.91} & \textcolor{gray}{36.66} & \textcolor{gray}{96.62} \\
\addlinespace[1pt]
Delete-SGLang & \RRdelta{27.27}{softgreen}{-1.35} & 92.44 & \RRdelta{50.30}{softgreen}{-12.70} & 89.10 & \RRdelta{26.70}{softgreen}{-6.00} & 80.97 & \RRdelta{15.00}{softgreen}{-7.30} & 92.90 & \RRdelta{29.82}{softgreen}{-6.84} & 88.85 \\
Delete-PORTAL & \RRdelta{27.95}{softgreen}{-0.67} & 97.22 & \RRdelta{55.00}{softgreen}{-8.00} & 95.62 & \RRdelta{26.40}{softgreen}{-6.30} & 85.46 & \RRdelta{16.70}{softgreen}{-5.60} & 97.78 & \RRdelta{31.51}{softgreen}{-5.15} & 94.02 \\
\addlinespace[1pt]
Headroom-SGLang & \RRdelta{28.67}{softred}{+0.05} & 94.57 & \RRdelta{59.67}{softgreen}{-3.33} & 91.05 & \RRdelta{34.90}{softred}{+2.20} & 87.98 & \RRdelta{20.00}{softgreen}{-2.30} & 88.35 & \RRdelta{35.81}{softgreen}{-0.85} & 90.49 \\
Headroom-PORTAL & \RRdelta{31.21}{softred}{+2.59} & 98.28 & \RRdelta{59.00}{softgreen}{-4.00} & 97.23 & \RRdelta{34.90}{softred}{+2.20} & 98.13 & \RRdelta{18.33}{softgreen}{-3.97} & 98.31 & \RRdelta{35.86}{softgreen}{-0.80} & 97.99 \\
\midrule
\multicolumn{1}{@{}l|}{}
& \multicolumn{10}{c@{}}{SWE-bench Verified} \\
\midrule
\textcolor{gray}{Full} & \textcolor{gray}{36.60} & \textcolor{gray}{98.30} & \textcolor{gray}{71.60} & \textcolor{gray}{97.44} & \textcolor{gray}{42.40} & \textcolor{gray}{98.27} & \textcolor{gray}{23.20} & \textcolor{gray}{98.22} & \textcolor{gray}{43.45} & \textcolor{gray}{98.06} \\
\addlinespace[1pt]
Delete-SGLang & \RRdelta{31.80}{softgreen}{-4.80} & 92.26 & \RRdelta{53.80}{softgreen}{-17.80} & 88.75 & \RRdelta{35.00}{softgreen}{-7.40} & 89.03 & \RRdelta{17.60}{softgreen}{-5.60} & 92.60 & \RRdelta{34.55}{softgreen}{-8.90} & 90.66 \\
Delete-PORTAL & \RRdelta{34.40}{softgreen}{-2.20} & 98.33 & \RRdelta{60.40}{softgreen}{-11.20} & 97.49 & \RRdelta{35.80}{softgreen}{-6.60} & 98.04 & \RRdelta{22.80}{softgreen}{-0.40} & 97.19 & \RRdelta{38.35}{softgreen}{-5.10} & 97.76 \\
\addlinespace[1pt]
Headroom-SGLang & \RRdelta{36.20}{softgreen}{-0.40} & 92.51 & \RRdelta{72.80}{softred}{+1.20} & 91.60 & \RRdelta{42.60}{softred}{+0.20} & 89.99 & \RRdelta{25.40}{softred}{+2.20} & 88.03 & \RRdelta{44.25}{softred}{+0.80} & 90.53 \\
Headroom-PORTAL & \RRdelta{38.80}{softred}{+2.20} & 98.27 & \RRdelta{72.20}{softred}{+0.60} & 97.25 & \RRdelta{42.80}{softred}{+0.40} & 98.16 & \RRdelta{24.80}{softred}{+1.60} & 98.30 & \RRdelta{44.65}{softred}{+1.20} & 98.00 \\
\bottomrule
\end{tabular}
\end{table*}

%% file: Tables/appendix_qwen4_result.tex

\begin{table}[t]
\centering
\caption{Task effectiveness and cache hit rate (CHR) on \textbf{Qwen4-35B-A3B-FP8} across SWE-bench, $\tau^2$-bench, and AppWorld.}
\label{tab:appendix-qwen4}
\footnotesize
\setlength{\tabcolsep}{0pt}
\renewcommand{\arraystretch}{1.05}
\providecommand{\RRdelta}[3]{\mbox{#1\textsubscript{\textcolor{#2}{#3}}}}
\begin{tabular*}{\columnwidth}{@{}>{\raggedright\arraybackslash}p{2.38cm}@{\extracolsep{\fill}}lclc@{\extracolsep{0pt}}}
\toprule
\multirow{2}{*}{\textbf{Method}}
  & \multicolumn{2}{c}{\textbf{SWE-bench Lite}}
  & \multicolumn{2}{c}{\textbf{SWE-bench Verified}} \\
\cmidrule(lr){2-3}\cmidrule(l){4-5}
  & Pass $\uparrow$ & CHR $\uparrow$ & Pass $\uparrow$ & CHR $\uparrow$ \\
\midrule
\textcolor{gray}{Full}
  & \textcolor{gray}{50.33} & \textcolor{gray}{97.85}
  & \textcolor{gray}{61.40} & \textcolor{gray}{97.81} \\
\addlinespace[1pt]
Delete-SGLang
  & \RRdelta{44.00}{softgreen}{-6.33} & 87.17
  & \RRdelta{55.00}{softgreen}{-6.40} & 87.28 \\
Delete-PORTAL
  & \RRdelta{50.00}{softgreen}{-0.33} & 97.38
  & \RRdelta{56.00}{softgreen}{-5.40} & 97.44 \\ 
\addlinespace[1pt]
Headroom-SGLang
  & \RRdelta{53.33}{softred}{+3.00} & 89.37
  & \RRdelta{60.40}{softgreen}{-1.00} & 89.67 \\
Headroom-PORTAL
  & \RRdelta{52.33}{softred}{+2.00} & 97.57
  & \RRdelta{61.00}{softgreen}{-0.40} & 97.54 \\
\midrule
  & \multicolumn{2}{c}{\textbf{$\tau^2$-bench}}
  & \multicolumn{2}{c}{\textbf{AppWorld}} \\
\midrule
\textcolor{gray}{Full}
  & \textcolor{gray}{40.65} & \textcolor{gray}{92.68}
  & \textcolor{gray}{73.21} & \textcolor{gray}{91.58} \\
Reprefill
  & 38.13 & 89.28
  & 73.81 & 81.82 \\
\portal
  & 41.01 & 93.14
  & 76.19 & 91.88 \\
\bottomrule
\end{tabular*}
\end{table}

%% file: Tables/appendix_qwen4_efficiency.tex

\begin{table}[!b]
\centering
\caption{\textbf{Qwen4-35B-A3B-FP8 Replay Efficiency.} End-to-end replay across the 245-turn 36K SWE-bench trace at $TP{=}4$, $bs{=}1$, and 82K HBM top, and $TP{=}2$ masked replay under 16K HBM bottom with 50\% single-request hiding and 56\% concurrent $C{=}4$ hiding over 26K active context. Wall time is in seconds and TTFT, P95, and TPOT are in milliseconds; lower is better except Speedup.}
\label{tab:bs1-latency-qwen4}
\footnotesize
\setlength{\tabcolsep}{2.5pt}
\renewcommand{\arraystretch}{1.06}
\begin{tabular*}{\columnwidth}{@{\extracolsep{\fill}}lrrrrr@{}}
\toprule
\multicolumn{6}{c}{\textbf{36K SWE-bench Trace Replay, $TP{=}4$, $bs{=}1$}} \\
\midrule
\textbf{Method} & \textbf{Wall} & \textbf{TTFT} & \textbf{P95} & \textbf{TPOT} & \textbf{Uncached} \\
\midrule
Reprefill & 311.6 & 249.2 & 548.3 & 4.84 & 2.06M \\
\portal & 290.8 & 152.2 & 182.9 & 4.85 & 0.42M \\
\midrule
& \multicolumn{2}{c}{\textbf{12K, $bs{=}1$, $TP{=}2$}} & \multicolumn{3}{c}{\textbf{Tight-HBM, $C{=}4$, $TP{=}2$}} \\
\cmidrule(lr){2-3}\cmidrule(l){4-6}
\textbf{Method} & \textbf{TTFT} & \textbf{TPOT} & \textbf{Wall} & \textbf{TTFT} & \textbf{Speedup} \\
\midrule
Reprefill & 133.5 & 5.26 & 3.03 & 348.3 & $1.00\times$ \\
\portal & 73.3 & 5.27 & 2.11 & 161.0 & $1.44\times$ \\
\bottomrule
\end{tabular*}
\end{table}

%% file: Tables/appendix_extreme_fragmentation.tex

\begin{table*}[t]
\centering
\caption{\textbf{Extreme context fragmentation on Qwen3-Coder-30B.} \portal latency and performance relative to \textit{Reprefill}.}
\label{tab:appendix-fragmentation}
\footnotesize
\setlength{\tabcolsep}{4pt}
\renewcommand{\arraystretch}{1.12}
\begin{tabular*}{\textwidth}{@{\extracolsep{\fill}}rrrrrrrrr@{}}
\toprule
\multicolumn{3}{c}{\textbf{Fragmentation}}
& \multicolumn{2}{c}{\textbf{TTFT}}
& \multicolumn{2}{c}{\textbf{Decode TPOT}}
& \multicolumn{2}{c}{\textbf{Single-turn E2E}} \\
\cmidrule(lr){1-3}\cmidrule(lr){4-5}\cmidrule(lr){6-7}\cmidrule(l){8-9}
$G$ (tokens) & Spans $K$ & Mixed pages
& ms & Speedup & ms & Change & ms & Speedup \\
\midrule
$16{,}384$ &      4 &     0 &  73.0 & $7.0\times$ & 3.725 & $-2.4\%$ & 546.0 & $1.82\times$ \\
$4{,}096$  &     10 &     0 &  57.3 & $8.9\times$ & 3.726 & $-2.4\%$ & 530.5 & $1.88\times$ \\
$512$     &     66 &     0 &  59.5 & $8.6\times$ & 3.727 & $-2.4\%$ & 532.8 & $1.87\times$ \\
$64$      &    514 &     0 &  90.0 & $5.7\times$ & 3.810 & $-0.3\%$ & 573.9 & $1.74\times$ \\
\cmidrule(lr){1-9}
$32$      &  1,026 & 1,024 &  75.7 & $6.8\times$ & 3.873 & $+1.4\%$ & 567.5 & $1.76\times$ \\
$8$       &  4,098 & 1,024 &  81.0 & $6.3\times$ & 3.766 & $-1.4\%$ & 559.3 & $1.78\times$ \\
$2$       & 16,386 & 1,024 & 150.7 & $3.4\times$ & 3.819 & $+0.1\%$ & 635.7 & $1.57\times$ \\
$1$       & 32,770 & 1,024 & 258.0 & $2.0\times$ & 4.000 & $+4.9\%$ & 766.0 & $1.30\times$ \\
\midrule
\textit{Reprefill} & --- & 0 & 511.5 & $1.0\times$ & 3.817 & $0.0\%$ & 996.2 & $1.00\times$ \\
\bottomrule
\end{tabular*}

\vspace{3pt}
\begin{minipage}{\textwidth}
\footnotesize
\textit{Setup:} $bs=1$, $TP=4$, $P=64$, and a 96K-token HBM budget.
Each turn uses a 69.6K-token canonical context with $50\%$ hidden (34.8K tokens), appends 512 visible tokens, and decodes 128 tokens.
Results average six masked turns after warming the canonical prefix.
A shared, page-aligned 4K control header fixes \textit{Reprefill}'s invalidation point; its baseline applies to all $G$.
\end{minipage}
\end{table*}